\documentclass[sn-nature]{sn-jnl}

\usepackage[T1]{fontenc}
\usepackage{graphicx}
\graphicspath{{figures/}}
\usepackage{multirow}
\usepackage{amsmath,amssymb,amsfonts}
\usepackage{amsthm}
\usepackage{mathrsfs}
\usepackage[title]{appendix}
\usepackage{xcolor}
\usepackage{textcomp}
\usepackage{manyfoot}
\usepackage{booktabs}
\usepackage{tabularx}
\usepackage[font=footnotesize,labelfont=bf]{caption}
\usepackage{geometry}
\usepackage{bm}
\DeclareMathSizes{12}{12}{8}{7}
\DeclareMathSizes{11}{11}{7.5}{7}
\DeclareMathSizes{10.95}{10.95}{7.5}{7}
\DeclareMathSizes{10.5}{10.5}{7.5}{7}
\DeclareMathSizes{10bp}{10bp}{7.5}{7}
\DeclareMathSizes{10}{10}{7.5}{7}
\DeclareMathSizes{9.5}{9.5}{7}{7}
\DeclareMathSizes{9}{9}{7}{7}
\DeclareMathSizes{8.5}{8.5}{7}{7}
\DeclareMathSizes{8}{8}{7}{7}

\newcommand{\E}{\mathbb{E}}

\newcommand{\R}{\mathbb{R}}
\newcommand{\rev}[1]{#1}

\begin{document}

\title[Disentangling cell state and abundance in spatial omics]{Disentangling the causal roles of cell state and abundance in spatial omics}

\author*[1]{\fnm{Amir} \sur{Asiaee}}\email{amir.asiaeetaheri@vumc.org}
\author[1]{\fnm{Siyuan} \sur{Ma}}
\author[2]{\fnm{Hirak} \sur{Sarkar}}

\affil*[1]{\orgdiv{Department of Biostatistics}, \orgname{Vanderbilt University Medical Center}, \orgaddress{\city{Nashville}, \state{TN}, \country{USA}}}
\affil[2]{\orgdiv{Department of Computer Science, College of Connected Computing}, \orgname{Vanderbilt University}, \orgaddress{\city{Nashville}, \state{TN}, \country{USA}}}

\abstract{Spatial omics links neighboring cells to molecular responses, but prevailing analyses conflate neighborhood composition with cellular activity. We introduce SpatialCausal, an open-source framework for spatial transcriptomics, protein imaging, and RNA--protein co-assays that distinguishes changes in neighboring-cell state at fixed composition from replacement of one cell type by another. It combines spatially buffered cross-fitting, block-aware uncertainty, overlap diagnostics, contamination controls, and held-out spatial CRISPR validation. Across $2,000$ simulations on real tissue geometries, spatial-block standard errors reduced clustering-induced false positives from $70.8\%$ to $10.4\%$, and scoring $15\text{--}75\,\mu\text{m}$ outer-ring neighbors reduced bleed-induced calls from $100\%$ to $7.6\%$. In human renal, breast, and colorectal tumors, neighboring T-cell activity tracked epithelial antigen-presentation and checkpoint markers more consistently than T-cell abundance, including IDO-1 in $21$ of $23$ evaluable colorectal patients. SpatialCausal provides a reproducible workflow for separating interpretable neighborhood associations from spatial artifacts while making support, bleed, and single-slide identifiability limits explicit.}


\maketitle

Spatial omics relates a target ``receiver'' cell's molecular state to the identities and functional states of its surrounding ``sender'' neighbors. Spatially barcoded capture arrays and single-cell imaging platforms---including RNA imaging (MERFISH, Xenium, CosMx) and multiplexed protein imaging (CODEX)---have transformed tissue biology by preserving measurements within intact architecture~\cite{Stahl2016SpatialTranscriptomics,Chen2015MERFISH,Goltsev2018CODEX,Schurch2020CRC}. In tumor immunology and tissue pathology, however, two distinct biological questions are routinely blurred together. One asks about immune cell abundance and local neighborhood composition, as in observational atlases linking $\text{CD4}^+$ T-cell frequency and the $\text{CD4}^+:\text{CD8}^+$ ratio at the tumor boundary to patient survival~\cite{Schurch2020CRC}. A second asks about functional state. Heavily infiltrated tumors often fail to respond to therapy when resident T cells are exhausted or quiescent. Conversely, compared with dense but quiescent infiltrates, even smaller numbers of active effector T cells can trigger strong interferon signaling, antigen presentation, and immune checkpoints~\cite{Ribas2018Checkpoint}. Two tumor microregions with nearly identical $\text{CD8}^+$ T-cell densities can therefore differ sharply in effector activity. Two measurement constraints further complicate interpretation. First, because local cell-type proportions sum to 100\%, raising T-cell fraction at a fixed neighbor count must displace other cell types. Second, apparent neighborhood links can arise from lateral bleed, when RNA or protein signals from touching neighbors spill into a receiver cell. A rigorous spatial analysis must therefore specify whether it targets a shift in neighbor composition or a shift in neighbor functional state before interpreting receiver phenotypes.

Existing spatial communication and niche tools measure different properties of cellular neighborhoods. Ligand--receptor methods infer candidate molecular interactions or ligand transport~\cite{Jin2021CellChat,Jin2025CellChatV2,Efremova2020CellPhoneDB,Browaeys2020NicheNet,Dimitrov2022Comparison,Dimitrov2024LIANA,Li2023SpatialDM,Cang2023COMMOT}. In parallel, local-niche and graph models quantify how surrounding cells predict receiver expression or covary with neighbor composition~\cite{Tanevski2022MISTy,JerbyArnon2022DIALOGUE,Palla2022Squidpy,Fischer2023NCEM,Zhu2024Spacia,Agrawal2024NiCo,Fischer2025NicheCompass,Reshef2026VIMA,Zhao2026SPER,Eliason2026SHADE,Megas2026Celcomen,Ji2026CauSTI,Anzum2026Counterfactual,CellWHISPER2026}. Although useful for screening, a communication score or predictive importance weight does not by itself define a clean hypothetical shift on the neighborhood. Because local cell-type proportions must sum to 100\%, increasing one lineage's share requires reducing another's. An abundance comparison must therefore name the reference cell type being replaced. A state comparison instead shifts the functional state of existing sender cells while holding local composition fixed. Common composite scores that multiply sender share by sender state mix these two questions and can leave few cells with comparable tissue backgrounds across high and low exposure. Formalizing each comparison separately as a defined shift on each cell's observed neighborhood---a modified treatment policy---makes the required background adjustments and tissue-comparability conditions explicit~\cite{HaneuseRotnitzky2013,Diaz2023MTP}.

Estimating these shifts accurately also requires addressing border contamination, selection bias, and spatial dependence. Optical spread and imperfect segmentation spill transcripts across $0\text{--}15\,\mu\text{m}$ cell borders~\cite{MarcoSalas2025Xenium,Bilous2026SPLIT}, and fluorescence bleed can similarly contaminate adjacent cells in multiplexed protein imaging. At the same time, nearby cells share tissue gradients and overlapping neighborhoods, so splitting cells randomly into training and test folds leaks spatial correlation across folds~\cite{Paciorek2010SpatialConfounding,Roberts2017BlockCV,Reich2021SpatialCausalReview,Gilbert2024SpatialEstimators}. Simply dropping receiver cells that touch a sender inside the $0\text{--}15\,\mu\text{m}$ contact zone alters the analyzed population. Worse, it induces collider bias---creating a false link by filtering on a shared downstream outcome---whenever local signaling and unmeasured receiver inflammation jointly recruit touching T cells. Statistically adjusting for touching senders can introduce the same bias if signaling recruits those contacts.

Because observational tissue maps alone cannot rule out unmeasured shared tissue factors, pooled spatial CRISPR screens offer experimental validation alongside single-cell perturbation and genetic-instrument frameworks~\cite{Dhainaut2022PerturbMap,Binan2025PerturbFISH,Gu2025CRISPRmap,Saunders2025PerturbMulti,Shen2026SpatialPerturbSeq,Baysoy2026PerturbDBiT,Dong2023CINEMAOT,Qiu2026scIVCCC,PopCorn2026}. However, targeted imaging panels measure only a few hundred genes, so many knockouts leave a weak transcriptional footprint. Even on dissociated single-cell Perturb-seq screens, deep-learning models often fail to outperform simple linear baselines~\cite{AhlmannEltze2025Linear}. Reliable spatial perturbation benchmarking therefore requires three safeguards~\cite{AronowSamii2017Interference,Lyu2026SourceGeometry}. First, weak knockouts that fail to separate perturbed from control cells within specimens must be filtered out. Second, model fitting and testing must use disjoint held-out data splits. Third, analyses of biological neighbor effects (perturbation spillover, distinct from optical border bleed) must standardize by each unit's total number of perturbed neighbors, which otherwise tracks local cell packing.

Here we introduce SpatialCausal, an open-source statistical framework and Python package (\url{https://github.com/AsiaeeLab/spatialcausal}) that separates shifts in neighboring cell state from replacing one cell type with another in spatial omics. We formalize state shifts and reference cell-type replacements as distinct receiver-level comparisons. To estimate covariate-adjusted partial regression slopes on measured cell and tissue features without overfitting, we use double machine learning (DML), fitting background models on training splits and testing the remaining variation on held-out splits~\cite{Chernozhukov2018DML}. We split data by whole donor or across physical spatial buffers to prevent spatial leakage. SpatialCausal pairs estimation with tissue-overlap checks (confirming that cells at high and low exposure share comparable backgrounds) and lineage-negative bleed markers (proteins absent from receiver cells). For perturbation screens, it adds workflows for filtering CRISPR knockouts to those with reproducible mRNA proxy scores (surrogates separating cells carrying a given perturbation from controls) and measuring neighbor spillover. We test these safeguards across $2,000$ tissue simulations built on real coordinates, communication tool benchmarks, and nine public spatial multi-omic and CRISPR datasets. These datasets span three complementary regimes. Three RNA-and-protein tumor co-assays (two human renal carcinomas and one breast carcinoma) pair independent protein readouts with cross-lineage bleed controls. A $35$-patient colorectal cancer tissue microarray tests donor-held-out and within-core generalization, and five spatial CRISPR screens supply experimental perturbation ground truth. These benchmarks show when SpatialCausal recovers calibrated estimates and when a static single slide cannot separate signaling from unmeasured shared tissue patterns. Applied to human renal, breast, and $35$-patient colorectal carcinomas, SpatialCausal uncovers neighboring T-cell state links to epithelial antigen presentation and immune checkpoints that T-cell abundance alone obscures.

\section*{Results}

\subsection*{Overview of SpatialCausal and nine-cohort benchmark design}

\begin{figure}[t!]
\centering
\includegraphics[width=\textwidth]{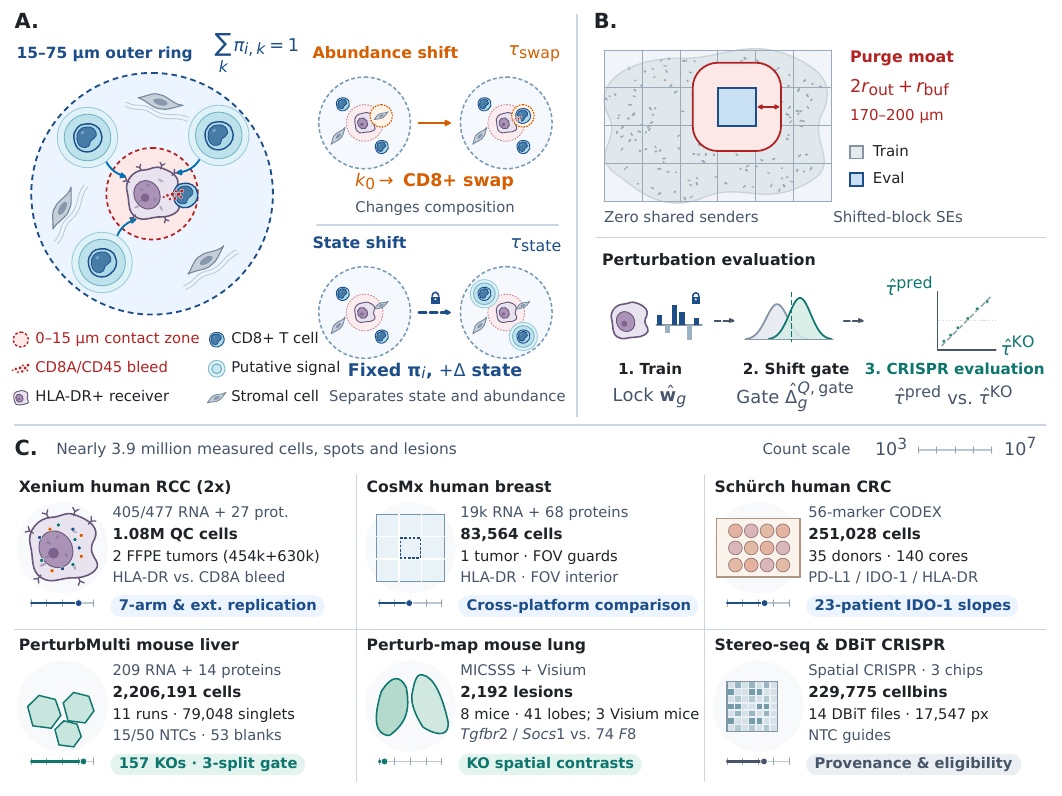}
\caption{\textbf{Overview of the SpatialCausal framework and nine-dataset benchmark.}
\textbf{A.} Concentric decomposition of each receiver cell's neighborhood into an operational $0\text{--}15\,\mu\text{m}$ contact zone subject to lateral segmentation and optical bleed and a $15\text{--}75\,\mu\text{m}$ outer ring governed by the closed composition simplex ($\sum_k \pi_{i,k} = 1$). SpatialCausal separates reference-explicit cell replacement ($\tau_{\mathrm{swap}}$) from shifts in the functional state of existing sender cells ($\tau_{\mathrm{state}}$).
\textbf{B.} Top: physically buffered two-dimensional spatial block cross-fitting purges training receivers within $2 r_{\mathrm{out}} + r_{\mathrm{buf}}$ (twice the outer ring radius plus buffer margin) of held-out evaluation blocks so training and evaluation rings share zero sender cells, paired with shifted-block or donor-clustered standard errors. Bottom: three-split perturbation evaluation locks linear surrogate weights $\widehat{\mathbf{w}}_g$ for perturbation $g$ on training biological units, enforces a run-residualized first-stage shift gate ($\widehat{\Delta}_g^{Q,\mathrm{gate}}$) on gating units, and compares scaled observational slopes ($\widehat{\tau}_{g,h}^{\mathrm{pred}}$) against experimental CRISPR effects ($\widehat{\tau}_{g,h}^{\mathrm{KO}}$) for protein $h$ on untouched evaluation tissue.
\textbf{C.} Summary of the nine spatial multi-omic and spatial CRISPR datasets (nearly $3.9$ million measured cells, spots, and clonal lesions) analyzed across discovery, external replication, and perturbation benchmarks.}
\label{fig:fig1}
\end{figure}

\rev{We evaluated SpatialCausal across nine public datasets spanning nearly $3.9$ million measured cells, spatial spots, and clonal lesions (four human tumor cohorts and five spatial CRISPR screens; Supplementary Table~S1).} To separate neighboring cell state from cell-type replacement and boundary bleed, we split each eligible receiver cell's neighborhood into two zones (\textbf{Fig.~\ref{fig:fig1}A}). An inner $0\text{--}15\,\mu\text{m}$ contact zone captures touching membranes and lateral bleed, while a $15\text{--}75\,\mu\text{m}$ outer ring spans paracrine diffusion distances. Because outer-ring cell-type proportions $\bm{\pi}_i = (\pi_{i,1}, \dots, \pi_{i,K})$ sum to one, multiplying sender abundance by sender state mixes two separate questions (Methods and Supplementary Note~1). The first asks what happens when extra senders replace a named reference cell type $k_0$ ($\tau_{\mathrm{swap}}$). The second shifts the functional state of existing senders by a step $\Delta$ while holding local composition fixed ($\tau_{\mathrm{state}}$). Conversely, discarding receivers that touch a sender inside the contact zone causes downstream-selection (collider) bias whenever signaling and unmeasured receiver factors jointly recruit touching T cells (Corollary~1 in Supplementary Note~1). We therefore retain all eligible receivers---target cells meeting minimum total and sender counts in the outer ring (Methods)---on a single shared cell set across primary comparisons. To block baseline contact bleed, we adjust for cell morphology (cell area, nuclear area, transcript depth) and touching-neighbor features (contact sender count and state). We then jointly estimate sender-state and reference-specific abundance slopes alongside their interaction~\cite{HaneuseRotnitzky2013,Diaz2023MTP}. Because adjusting for contact can itself create a spurious collider link if signaling recruits touching senders, we pair every fit with two checks: omitting contact terms and testing the zero-contact subset.

DML estimates partial slopes after cross-fitted adjustment for measured covariates, fitting baseline models on one tissue split and scoring the remaining unexplained signal on a held-out split. To prevent spatial correlation from leaking between folds, we split multi-donor cohorts by whole specimen. On single-specimen maps, we separate training and evaluation blocks by a physical buffer of width $2 r_{\mathrm{out}} + r_{\mathrm{buf}}$ ($170\text{--}200\,\mu\text{m}$; \textbf{Fig.~\ref{fig:fig1}B}), where $r_{\mathrm{out}}$ is the outer ring radius and $r_{\mathrm{buf}}$ is an extra margin. To account for residual spatial correlation within donors or across spatial blocks (averaged over half-block grid shifts so block borders do not bisect correlated clusters), we compute cluster-robust Liang--Zeger standard errors~\cite{LiangZeger1986}. Automated diagnostics also test whether baseline cell and tissue features already predict the exposure and whether cells in the top and bottom thirds of exposure share comparable backgrounds (propensity-score overlap)~\cite{Robins1994DR,Crump2009Overlap}. Diagnostics further audit lineage-negative bleed markers---such as T-cell CD8A on epithelial cells~\cite{Lipsitch2010NegativeControls}---withholding overlap-gated estimates when support falls below our $25\%$ floor (Supplementary Note~2).

Because targeted spatial CRISPR panels measure few genes and many knockouts leave weak footprints, SpatialCausal extends this pipeline with a three-split experimental validation workflow (\textbf{Fig.~\ref{fig:fig1}B}). To test whether observational mRNA-to-protein slopes predict a knockout's effect on downstream proteins, we first lock a regularized linear mRNA proxy score (surrogate) separating cells carrying a given perturbation from controls on training imaging runs~\cite{VanderWeele2013Surrogate}. Before scoring untouched evaluation tissue, we require that proxy score to shift reproducibly on separate held-out gating runs after removing slide batch effects. We also test whether knockouts alter neighboring cells or nearby clonal tumor lesions (biological spillover) after standardizing by each receiver unit's total perturbed-neighbor count~\cite{HudgensHalloran2008Interference,Athey2018ExactPvalues}. Together, these observational atlases and perturbation screens form the nine-dataset benchmark summarized in \textbf{Fig.~\ref{fig:fig1}C} (Supplementary Table~S1).

\subsection*{Separating CD8 T-cell state from abundance and bleed in discovery human renal carcinoma}

\begin{figure}[t!]
\centering
\includegraphics[width=\textwidth]{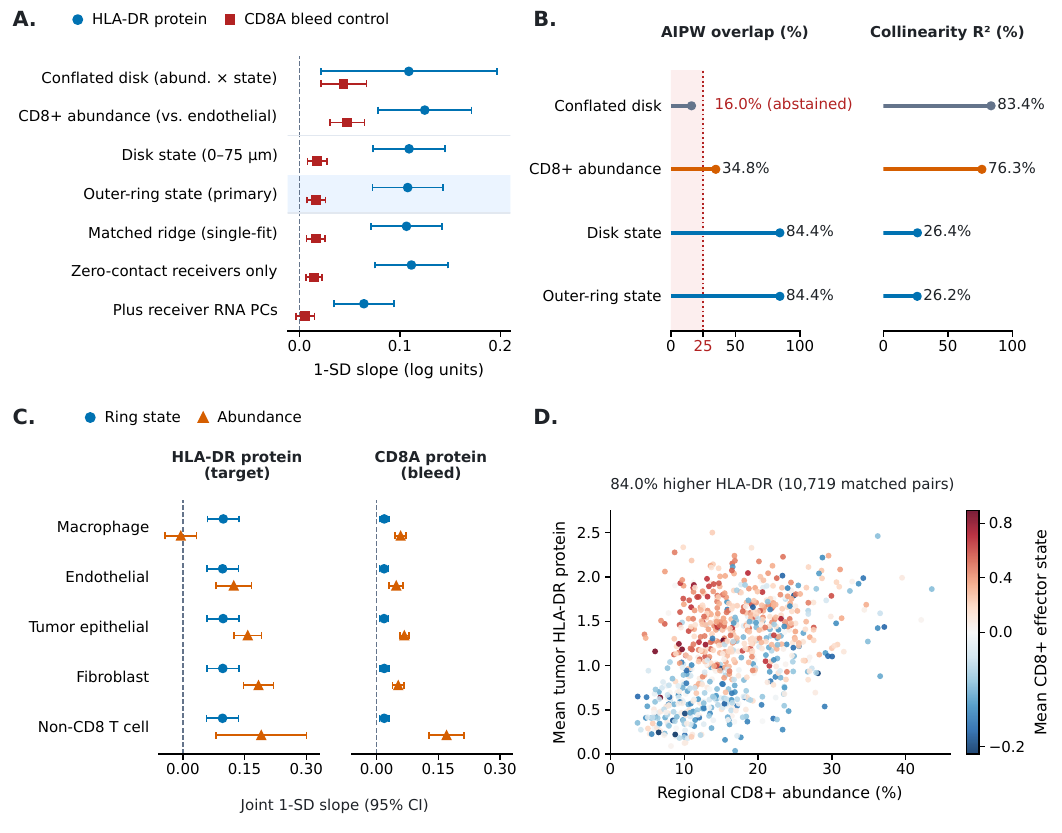}
\caption{\textbf{Separating $\text{CD8}^+$ T-cell effector state from compositional replacement and lateral bleed in discovery human renal cell carcinoma.}
\textbf{A.} Seven-specification crossed ablation on a common cohort of $n = 58,718$ screened $\text{PanCK}^+$ tumor epithelial receivers ($n = 57,777$ complete cases across the six full-cohort fits; $n = 40,461$ zero-contact receivers) in discovery Xenium RCC \#1 ($453,618$ quality-controlled cells from $465,534$ raw segmentations; $246$ spatial blocks, $123$ effective inference clusters in the primary outer-ring state model, shaded blue). Points and error bars show spatially buffered 1-SD shift estimates and 95\% Liang--Zeger cluster-robust confidence intervals for tumor HLA-DR protein (blue circles) and lineage-negative CD8A protein bleed (red squares).
\textbf{B.} Out-of-fold extreme-tertile AIPW propensity-overlap retention (left; shaded rose $<25\%$ abstention floor) and baseline covariate collinearity $R^2$ (right) across the four core exposure specifications. Conflated disk exposure retains $16.0\%$ overlap and abstains under AIPW, whereas outer-ring state restores $84.4\%$ overlap and reduces collinearity to $26.2\%$.
\textbf{C.} Joint decomposition of outer-ring sender state (blue circles) and reference-specific $\text{CD8}^+$ abundance (vermilion triangles) across $n = 57,777$ receivers ($246$ blocks) for all five displaced reference lineages, faceted into tumor HLA-DR protein (left) and CD8A bleed control (right; $\pm 1.96$ cluster s.e.).
\textbf{D.} Mean tumor HLA-DR protein versus regional mean ring $\text{CD8}^+$ abundance across all $n = 741$ contiguous $250\,\mu\text{m} \times 250\,\mu\text{m}$ tumor tiles, colored by mean $\text{CD8}^+$ effector state. \rev{Header notes model-free concordance across $n = 10,719$ abundance-matched, state-divergent tile pairs ($84.0\%$ with higher HLA-DR in the higher-state tile; $40.9\%$ achieving higher HLA-DR despite strictly lower $\text{CD8}^+$ abundance).}}
\label{fig:fig2}
\end{figure}

Active $\text{CD8}^+$ T cells secrete interferon-$\gamma$, which induces antigen-presenting HLA-DR on neighboring tumor epithelium. To test whether neighboring $\text{CD8}^+$ T-cell state tracks tumor HLA-DR independently of T-cell density and border bleed, we analyzed the discovery 10x Genomics Xenium human renal cell carcinoma (RCC \#1) RNA-and-protein co-assay (\textbf{Fig.~\ref{fig:fig2}A}). This cohort yielded $57,777$ complete-case $\text{PanCK}^+$ tumor epithelial receivers (filtering, block counts, and zero-contact subset sizes in \textbf{Fig.~\ref{fig:fig2}A} and Supplementary Table~S2). Comparing seven exposure specifications and diagnostic variants exposed two immediate pitfalls in standard analyses (\textbf{Fig.~\ref{fig:fig2}A,B} and Supplementary Table~S2). First, multiplying sender abundance by sender state on the full $0\text{--}75\,\mu\text{m}$ disk made the combined exposure $83.4\%$ predictable on held-out folds from background features. Top-third and bottom-third cells therefore occupied almost non-overlapping tissue environments. Under binary sender coding, only $16.0\%$ of top- and bottom-third receivers met the augmented inverse-probability weighting (AIPW) overlap criterion---below our $25\%$ floor. AIPW therefore withheld its contrast, whereas DML still issued a positive slope despite poor support; alternative score scalings likewise failed gating (Supplementary Table~S2). Second, isolating pure $\text{CD8}^+$ abundance replacing endothelial cells restored overlap ($34.8\%$) and tracked tumor HLA-DR protein ($0.125$ log-intensity units per 1-SD exposure shift). However, pure abundance absorbed the highest false-positive T-cell CD8A protein bleed onto tumor cells among single-exposure fits ($0.047$ log units), reflecting lateral membrane spillover in dense infiltrates.

Estimating full-disk $\text{CD8}^+$ effector state after adjusting for cell morphology and neighborhood composition already restored matched-background overlap, though it retained contact-zone exposure (\textbf{Fig.~\ref{fig:fig2}A,B}). Isolating within-$\text{CD8}^+$ cytotoxic effector state (combining Granzyme~B protein with \emph{GZMB}, \emph{PRF1}, \emph{GZMA}, and \emph{CCL5} mRNA) in the outer ring maintained $84.4\%$ overlap while cutting baseline predictability ($R^2$) to $26.2\%$. A one-SD effector-state shift tracked higher tumor HLA-DR protein ($0.108$ log-intensity units) alongside concordant increases in \emph{HLA-DRA}, \emph{CXCL9}, and \emph{CXCL10} mRNA. At the same time, outer-ring state cut CD8A bleed by $65.4\%$ relative to abundance, although a modest positive residual remained ($0.016$ log units; \textbf{Fig.~\ref{fig:fig2}A} and Supplementary Table~S2). This HLA-DR slope held under a single-step linear ridge regression using the same exposure and covariates (matched ridge), when excluding tumor cells within $75\,\mu\text{m}$ of the slide edge, and on the zero-contact subset (Supplementary Table~S2). Switching to RNA-only senders (dropping Granzyme~B protein from the state score) with receiver bleed adjustment attenuated the slope, remaining positive in the primary ring ($+0.036$) but statistically inconclusive at the wider $30\text{--}100\,\mu\text{m}$ ring. Adding the receiver's own concurrent RNA principal components lowered the slope to $0.064$, compatible with either partial downstream adjustment for interferon responses or removal of residual confounding (Supplementary Table~S2).

Fitting outer-ring state and abundance jointly across all five choices of which neighbor cell type is replaced showed that state slopes were stable across reference specifications whereas abundance slopes varied (\textbf{Fig.~\ref{fig:fig2}C} and Supplementary Table~S2). Across all five baselines (macrophage, endothelial, tumor epithelial, fibroblast, and non-CD8 T cells), the outer-ring state slope on tumor HLA-DR stayed nearly invariant ($0.096\text{--}0.098$ log units) with minimal CD8A bleed. Abundance slopes, by contrast, swung from $-0.005$ (replacing macrophages) to $+0.190$ (replacing non-CD8 T cells) while absorbing heavy CD8A bleed in every fit. This state pattern also held without any regression model across contiguous $250\,\mu\text{m}$ tumor tiles (\textbf{Fig.~\ref{fig:fig2}D}). Among $10,719$ abundance-matched, state-divergent tile pairs, the higher-state tile showed higher tumor HLA-DR in $84.0\%$ of pairs. In $40.9\%$ of those matched-divergent pairs, the higher-state tile showed higher tumor HLA-DR despite having a strictly \emph{lower} $\text{CD8}^+$ fraction than its partner. Across these tumor microregions, functional T-cell state therefore separated HLA-DR levels where $\text{CD8}^+$ density alone failed. We next tested estimator accuracy and uncertainty calibration in simulations built on real tissue coordinates before analyzing external human cohorts.

\subsection*{Real-geometry calibration, matched baselines, and communication benchmarks}

\begin{figure}[t!]
\centering
\includegraphics[width=\textwidth]{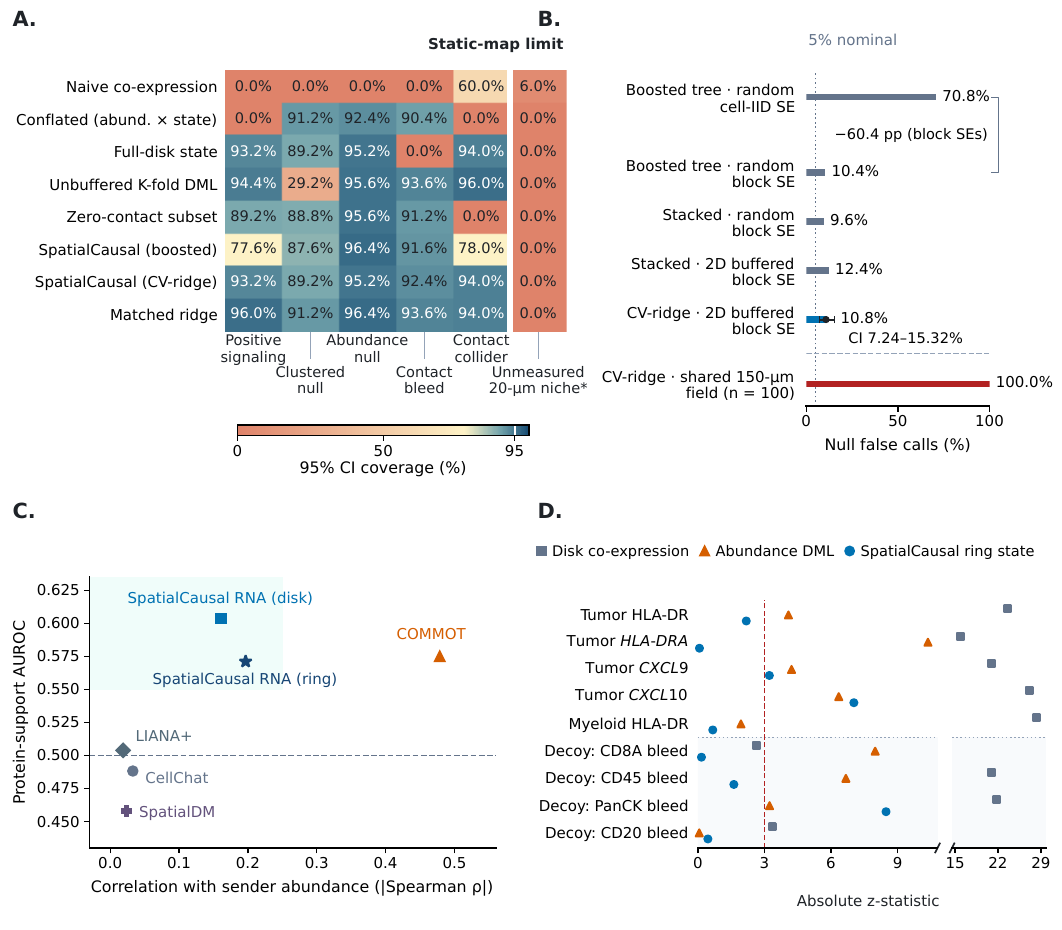}
\caption{\textbf{Controlled real-geometry simulation benchmark and comparison with cell--cell communication tools.}
\textbf{A.} Empirical 95\% confidence-interval coverage (\%) across $n = 250$ Monte Carlo replicates per scenario ($2,000$ simulated tissues on $100,984$ real Xenium RCC \#1 cells; $14,360$ eligible receivers per tissue) spanning positive signaling ($\tau = +0.25$, W1), independent spatial clustering null (W2), abundance-only null (W3), $0\text{--}15\,\mu\text{m}$ contact bleed (W4), contact-recruitment collider (W5), and the separated unmeasured $20\,\mu\text{m}$ micro-niche static-map limit (W8*, right column; white tick on color bar marks nominal $95\%$ coverage).
\textbf{B.} Spatial clustering null (W2) false-call rates ($\alpha = 0.05$, two-sided; dotted line, nominal $5\%$) across $n = 250$ replicates isolating fold splitting, nuisance learner, and variance estimator: switching from cell-IID to shifted spatial-block SEs drives the primary $60.4$-percentage-point drop ($70.8\%$ to $10.4\%$), buffered 2D CV-ridge achieves $10.8\%$ (exact 95\% binomial CI $[7.24\%, 15.32\%]$), and the paired $100$-replicate shared-$150\,\mu\text{m}$-field counterexample reaches $100.0\%$.
\textbf{C.} Two-dimensional trade-off of protein-support AUROC versus absolute Spearman correlation with raw sender cell-type fraction ($|\rho|$) across $n = 240$ shared ligand--receptor pairs on Xenium RCC \#1 for native RNA communication tools (CellChat, LIANA+, SpatialDM, COMMOT) and SpatialCausal RNA ranking scores ($0\text{--}75\,\mu\text{m}$ disk and $15\text{--}75\,\mu\text{m}$ outer ring; dashed line, chance $\text{AUROC} = 0.50$; shaded upper-left quadrant marks higher protein support with lower abundance coupling).
\textbf{D.} Uncapped absolute $z$-statistics across five $\text{CD8}^+$ interferon-response targets (above dotted line) and four cross-lineage bleed decoys (shaded bottom rows; $n = 2,518\text{--}17,887$ eligible receivers per axis) on a broken x-axis ($0\text{--}10.5$ and $14.5\text{--}29.5$), comparing disk co-expression (gray squares), abundance DML (vermilion triangles), and SpatialCausal ring-state DML (blue circles; vertical dashed line, $|z| = 3$).}
\label{fig:fig3}
\end{figure}

Because ground-truth effects are unobserved in human tumors, we benchmarked SpatialCausal across $2,000$ simulated tissues ($250$ replicates across eight scenarios, W1--W8). All simulations used real Xenium RCC \#1 cell coordinates (\textbf{Fig.~\ref{fig:fig3}A,B} and Supplementary Table~S3). Partitioning the map into four interleaved two-dimensional spatial folds kept minimum train--test receiver separation above $200\,\mu\text{m}$ (more than twice the outer ring radius), guaranteeing disjoint sender sets across training and evaluation rings. The eight scenarios tested positive outer-ring signaling (W1) alongside two zero-signaling nulls: independent spatial clustering (W2) and pure abundance effects (W3). Additional worlds tested contact-zone bleed (W4), signaling-induced contact recruitment (W5), weak versus strong batch-confounded CRISPR proxies (W6--W7), and an unmeasured $20\,\mu\text{m}$ shared micro-niche (W8).

Two unexpected methodological lessons emerged from the calibration audit (\textbf{Fig.~\ref{fig:fig3}A,B} and \textbf{Extended Data Fig.~\ref{fig:ed3}A}). First, under positive signaling ($\tau = +0.25$, W1), gradient-boosted trees inside buffered DML degraded nominal $95\%$ confidence-interval coverage to $77.6\%$. A factorial audit varying the adjustment model, split geometry, and variance estimator traced this drop to spatial overfitting: tree splits overfit smooth background fields even across the physical buffer, injecting small systematic bias. Replacing trees with cross-validated ridge inside buffered DML removed observed bias in W1 and restored coverage to $93.2\%$. That matched both an oracle generating-equation benchmark (with an in-sample fitted exposure model) and direct matched ridge regression ($96.0\%$; Supplementary Table~S3). By contrast, naive co-expression and combined abundance-and-state scoring collapsed to $0\%$ coverage.

Second, under the spatial-clustering null where sender and receiver fields cluster independently with zero true signaling (W2), switching from independent-cell to shifted spatial-block Liang--Zeger standard errors drove the decisive false-positive reduction. Holding random folds and tree models fixed, shifted spatial-block errors cut false-positive calls from $70.8\%$ down to $10.4\%$ (\textbf{Fig.~\ref{fig:fig3}B}). Holding stacked tree-and-linear models and shifted-block standard errors fixed, switching from random to buffered folds moved false calls slightly upward ($9.6\%$ to $12.4\%$), isolating variance estimation as the main driver of error control. Buffered cross-validated ridge DML produced $10.8\%$ false-positive calls, above the $5\%$ nominal rate and consistent with mean block standard errors sitting slightly below the empirical SD. Under the abundance-only null (W3), the same estimator reached $95.2\%$ coverage (Supplementary Table~S3). Across a spatial-range sweep up to $300\,\mu\text{m}$, shifted-block errors improved null control substantially relative to cell-level errors ($88.5\%\text{--}93.5\%$ versus nominal $95\%$). Under positive signaling, however, buffered coverage fell to $79.0\%$ at the longest range (Supplementary Note~4).

The remaining tissue worlds mapped the physical boundaries of single-snapshot inference (\textbf{Fig.~\ref{fig:fig3}A,B} and \textbf{Extended Data Fig.~\ref{fig:ed3}B}). Under pure contact-zone lateral bleed (W4), full-disk estimation suffered $100\%$ false-positive calls, whereas outer-ring separation dropped false calls to $7.6\%$. In extended-tail bleed simulations where spillover reached past the $15\,\mu\text{m}$ inner boundary into the outer ring, however, false calls rose up to $98\%$ (Supplementary Table~S3). When paracrine signaling recruited touching T cells (W5), retaining all eligible receivers without contact adjustment recovered the true slope ($94.0\%$ coverage). By contrast, adjusting for post-signaling contact collapsed the slope, and dropping touching receivers reduced the estimated slope by $76.1\%$ relative to the true effect on the common full-cohort SD scale (\textbf{Extended Data Fig.~\ref{fig:ed3}B}). Under an unmeasured $20\,\mu\text{m}$ micro-niche (W8), buffered ridge DML, boosted DML, and matched ridge all suffered $100\%$ false-positive calls, as did a matched null sharing an identical $150\,\mu\text{m}$ field (\textbf{Fig.~\ref{fig:fig3}A,B}). Static single slides therefore cannot distinguish signaling from unmeasured shared fields (Proposition~2 in Supplementary Note~1). In the batch-confounded CRISPR scenarios (W6--W7, evaluated on real liver data below), mRNA-proxy gating withheld $99.6\%$ of weak replicates versus $86.4\%$ false-positive calls ungated, leaving only one evaluable gated replicate. Propagating validation-run score-shift uncertainty raised strong-proxy coverage from $79.6\%$ to $84.0\%$, still below nominal (Supplementary Table~S3).

We next compared native CellChat, LIANA+, SpatialDM, and COMMOT against SpatialCausal's RNA-only ranking scores across $240$ shared directed sender-to-receiver ligand--receptor pairs on Xenium RCC \#1 (\textbf{Fig.~\ref{fig:fig3}C} and Supplementary Table~S3). Each tool ranked pairs using RNA alone, and we tested whether top-ranked pairs predicted protein validation labels from a separate modality in the same cells while maintaining low correlation with raw sender fraction. Plotting protein-support AUROC against sender-abundance correlation $|\rho|$ separated methods on protein-support ranking versus abundance coupling. COMMOT achieved the highest native protein support ($\text{AUROC} = 0.575$) but correlated strongly with sender fraction ($|\rho| = 0.479$), whereas CellChat, LIANA+, and SpatialDM stayed near chance. Both SpatialCausal's full-disk RNA score ($\text{AUROC} = 0.604$, $|\rho| = 0.161$) and its outer-ring score ($\text{AUROC} = 0.571$, $|\rho| = 0.197$) cut abundance coupling $2.4\text{--}3.0$-fold. Paired grouped bootstraps detected no AUROC difference versus COMMOT for either geometry (Supplementary Table~S3). All methods scored near chance both within the CosMx breast carcinoma cohort (analyzed below) and when transferring RCC rankings directly to CosMx without retraining (Supplementary Table~S3). We also tested a nine-target Xenium decoy benchmark pairing five $\text{CD8}^+$ interferon-response targets with four cross-lineage bleed decoys (\textbf{Fig.~\ref{fig:fig3}D}). Those decoys comprised three leukocyte markers (CD8A, CD45, CD20) measured on tumor epithelial receivers plus epithelial PanCK measured on myeloid receivers. Disk co-expression, abundance DML, and MISTy-style boosted models flagged leukocyte bleed alongside interferon targets. SpatialCausal's ring state prioritized \emph{CXCL9} and \emph{CXCL10} above $|z| = 3$ while keeping all three leukocyte bleed decoys low. By contrast, bright epithelial PanCK still produced a strong cross-border decoy signal on myeloid cells (\textbf{Fig.~\ref{fig:fig3}D} and Supplementary Note~2), confirming why lineage-negative controls remain essential.

\subsection*{Run-residualized surrogate gating calibrates single-cell CRISPR screens}

\begin{figure}[t!]
\centering
\includegraphics[width=\textwidth]{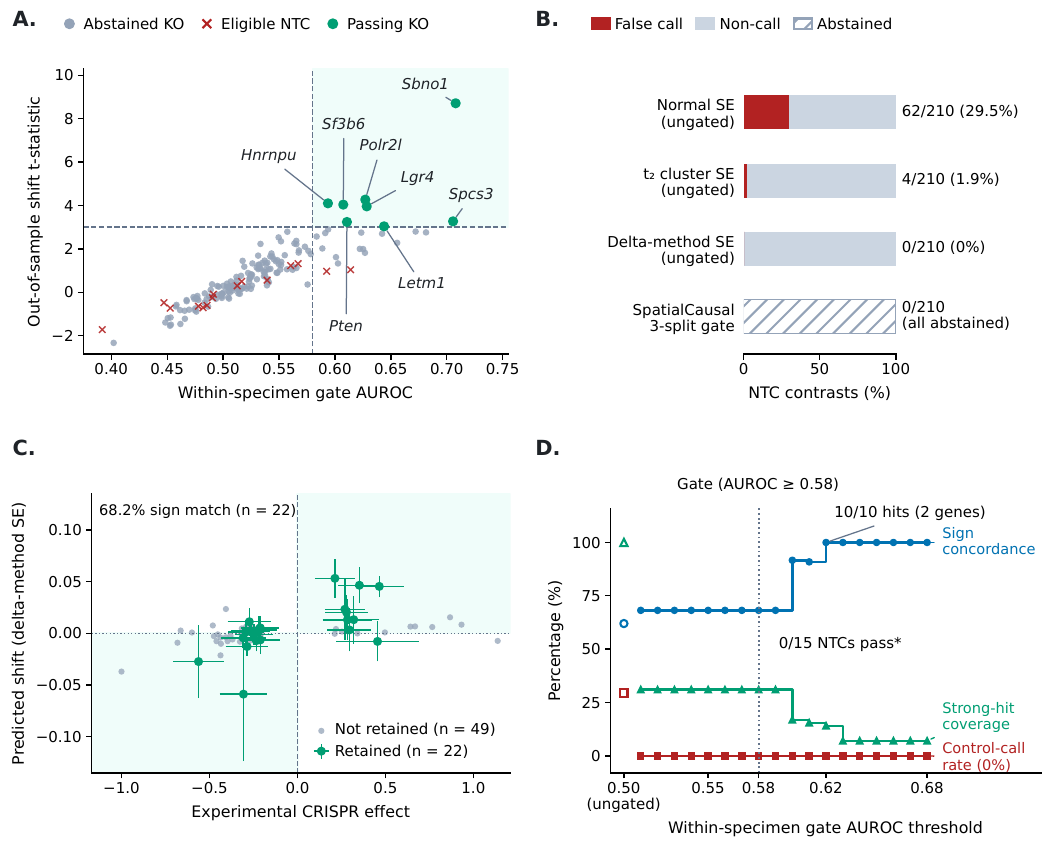}
\caption{\textbf{Within-specimen surrogate gating, exact control denominators, and held-out CRISPR shift evaluation in PerturbMulti.}
\textbf{A.} Within-specimen gate AUROC versus out-of-sample first-stage shift $t$-statistic across all sample-size-eligible perturbations ($n = 157$ target knockouts and $15$ of $50$ eligible non-targeting control [NTC] guides; training $n = 17,118$, gating $n = 14,902$ concordant hepatocytes). Dashed lines mark prespecified gate thresholds ($\text{AUROC} \ge 0.58$, $t \ge 3.0$; shaded upper-right quadrant); green circles label the eight passing target knockouts ($0/15$ eligible controls pass).
\textbf{B.} Outcome breakdown across all $210$ eligible NTC guide $\times$ protein contrasts ($15$ eligible control guides $\times 14$ antibody channels), visually separating issued false calls (red), issued non-calls (light gray), and gate-withheld abstentions (hatched) across ungated normal SEs ($62/210$, $29.5\%$), ungated $t_2$ cluster SEs ($4/210$, $1.9\%$), ungated $t_2$ delta-method SEs ($0/210$), and the gated SpatialCausal pipeline ($0/210$, all $210$ abstained). All $53$ technical blank barcodes fell below pre-fit sample-size minimums ($0/53$ eligible).
\textbf{C.} Experimental CRISPR protein effects ($\hat{\tau}_{g,h}^{\mathrm{KO}}$) versus $\widehat{\Delta}_g^{Q,\mathrm{gate}}$-scaled spatially buffered observational predictions ($\hat{\tau}_{g,h}^{\mathrm{pred}}$, fitted on $14,000$ sampled hepatocytes with delta-method SEs propagating gating-shift uncertainty) on untouched cohort M6 ($n = 43,333$ hepatocytes; $n = 71$ strong CRISPR contrasts with $|z| \ge 3.5$: $22$ retained across five passing genes [green circles, $68.2\%$ sign agreement, RMSE $0.297$ versus $0.311$ null; gene-cluster bootstrap $\Delta\text{RMSE}$ 95\% CI $[-0.0343, +0.0013]$; all eight passing genes $[-0.0156, -0.0023]$] and $49$ not retained [gray dots]; shaded quadrants indicate directional concordance; error bars, descriptive $\pm 1.96$ cluster s.e.).
\textbf{D.} Exploratory evaluation-cohort threshold sweep comparing ungated estimates (open symbols at $0.50$) against gated thresholds ($t \ge 3.0$) on sign concordance (blue), strong-hit coverage (green), and overall control-call rate (red; \rev{asterisk denotes $0/15$ eligible NTCs passing, leaving conditional control error undefined}; raising the floor to $\text{AUROC} \ge 0.62$ yields $10/10$ concordant hits across two genes).}
\label{fig:fig4}
\end{figure}

Because static human slides cannot rule out unmeasured confounders, we next evaluated SpatialCausal against genetic perturbations in intact tissue, starting with same-cell mRNA-to-protein calibration before testing neighbor spillover. To test whether same-cell observational slopes predict experimental knockout effects on downstream proteins without batch leakage, we analyzed the PerturbMulti mouse liver RNA-and-protein screen~\cite{Saunders2025PerturbMulti}. Linking the MERFISH transcript map to the sequential protein-and-RNA imaging subset ($14$ antibody channels) and retaining single-guide cells with matching RNA and protein guide barcodes yielded $75,353$ singlet hepatocytes (Supplementary Table~S4). We split hepatocytes by imaging run into six training runs, two gating runs, and untouched evaluation mouse cohort M6 (three runs from one mouse; run-level counts and sample-size minimums in \textbf{Fig.~\ref{fig:fig4}A,C} and Supplementary Table~S4). Pre-fit sample-size minimums excluded all $53$ technical blank barcodes while qualifying $15$ non-targeting control guides and $157$ target knockouts.

Because a $209$-gene MERFISH panel captures only a narrow slice of the transcriptome, most knockouts leave weak mRNA footprints that invite false alarms if left ungated. For each eligible knockout, we trained a linear mRNA proxy score on the training runs and required a reproducible batch-adjusted shift on the gating runs ($\text{AUROC} \ge 0.58$, $t \ge 3.0$). Because one large run supplied nearly all gating hepatocytes and four passing genes were absent from the second run, this gate tests within-specimen reproducibility dominated by a single run. Across those gating runs, it blocked all $15$ eligible non-targeting control guides ($0/15$; exact binomial upper bound in Supplementary Table~S4). It therefore withheld all $210$ held-out control contrasts ($15$ control guides $\times 14$ protein channels), leaving the false-positive rate among accepted controls undefined because zero controls passed (\textbf{Fig.~\ref{fig:fig4}A,B}). To predict a knockout's protein effect on M6, SpatialCausal estimates a covariate-adjusted slope regressing protein abundance on each cell's mRNA proxy, then multiplies that slope by the gating-run shift. Treating that estimated gating shift as fixed without gating rejected $62/210$ ($29.5\%$) control contrasts under a normal cutoff, and $4/210$ false calls persisted under a stricter $t_2$ cutoff reflecting three evaluation runs from one mouse (\textbf{Fig.~\ref{fig:fig4}B}). Propagating both slope and gating-shift uncertainty via the delta method reduced ungated control rejections to $0/210$ under either cutoff (\textbf{Fig.~\ref{fig:fig4}B} and Supplementary Note~3).

Eight of $157$ eligible knockouts ($5.1\%$: \emph{Sbno1}, \emph{Spcs3}, \emph{Polr2l}, \emph{Lgr4}, \emph{Sf3b6}, \emph{Hnrnpu}, \emph{Pten}, and \emph{Letm1}) cleared the prespecified gate across neighboring AUROC cutoffs (\textbf{Fig.~\ref{fig:fig4}A} and Supplementary Table~S4). On untouched cohort M6, scaled same-cell observational DML slopes matched experimental CRISPR direction across $60.7\%$ ($68/112$) of passing contrasts ($8$ genes $\times 14$ proteins; exact gene-level sign-flip $P = 0.141$). They also lowered RMSE relative to predicting zero ($0.1891$ versus $0.1971$; exact gene-level sign-flip $P = 0.023$). Excluding each guide's perturbed and control cells from the observational fit yielded consistent results (Supplementary Table~S4). Across all $157$ eligible knockouts, $71$ experimental protein contrasts met the strong-hit threshold ($|z| \ge 3.5$). The gate retained $22$ of those $71$ strong hits ($31.0\%$, spanning five genes), achieving $68.2\%$ sign agreement and lower RMSE while withholding hits that lacked a reliable panel mRNA proxy (\textbf{Fig.~\ref{fig:fig4}C}). In an exploratory M6 threshold sweep (not used for threshold selection), tightening the gate to $\text{AUROC} \ge 0.62$ selected a narrower subset in which all $10$ retained strong hits (from \emph{Sbno1} and \emph{Polr2l}) matched experimental sign with zero issued control calls (\textbf{Fig.~\ref{fig:fig4}D}). Within-specimen surrogate gating thus separates knockouts with reproducible transcriptional footprints from panel-uninformative perturbations before observational predictions are tested on held-out tissue.

\subsection*{In vivo spatial CRISPR clones validate immune remodeling and test inter-clonal spillover}

\begin{figure}[t!]
\centering
\includegraphics[width=\textwidth]{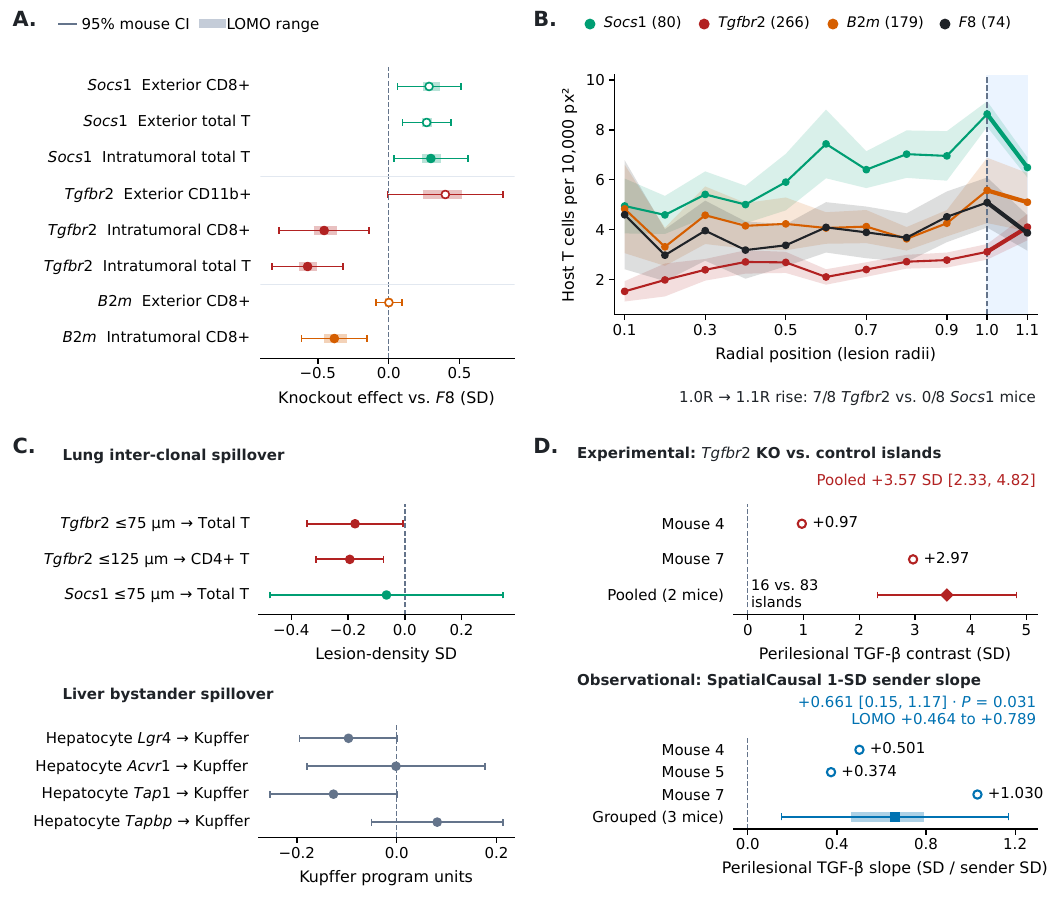}
\caption{\textbf{Multi-animal in vivo evaluation of non-cell-autonomous immune recruitment, exclusion, and inter-clonal spillover.}
\textbf{A.} Experimental intratumoral (filled circles) and exterior host-ring ($1.0 R\text{--}1.1 R$, open circles) immune density contrasts (SD units, residualized on log lesion area and lobe fixed effects), grouped by knockout comparing \emph{Socs1} KO ($n = 80$ lesions), \emph{Tgfbr2} KO ($n = 266$ lymphoid; $n = 206$ myeloid), and \emph{B2m} KO ($n = 179$) against neutral \emph{F8} control lesions ($n = 74$ lymphoid; $n = 57$ myeloid) across $n = 8$ mice ($41$ lung lobes) in Perturb-map MICSSS. Thin bars show 95\% mouse-clustered confidence intervals ($t_7$); thick translucent bands show leave-one-mouse-out (LOMO) ranges.
\textbf{B.} Paired within-mouse radial profiles of $\text{CD4}^+ + \text{CD8}^+$ T-cell density (cells per $10{,}000\,\text{px}^2$; mean $\pm$ s.e.m.\ across $n = 8$ mice, $n = 7$ with \emph{F8} clones) from clone core ($0.1 R$) to border ($1.0 R$, dashed line) and exterior host ring ($1.1 R$, shaded blue; bold terminal segments highlight border-to-exterior divergence rising in $7/8$ \emph{Tgfbr2} versus $0/8$ \emph{Socs1} mice).
\textbf{C.} Unit-separated exploratory spillover contrasts: top track shows degree-standardized H\'ajek inter-clonal spillover in Perturb-map lung (lesion-density SD, $t_7$ 95\% CI; $n = 97\text{--}246$ treated versus $456\text{--}534$ control receiver lesions across $8$ mice; $16$-test minimum Benjamini--Hochberg $q = 0.320$, within-lobe \emph{Tgfbr2}-minus-\emph{Socs1} swap $P = 0.396, 0.200$); bottom track shows hepatocyte-to-Kupffer macrophage bystander spillover in PerturbMulti liver (Kupffer program units, $\pm 1.96$ cluster s.e.; $n = 115\text{--}245$ treated versus $705$ control receivers).
\textbf{D.} Dual-track directional comparison of perilesional TGF-$\beta$ program induction on paired Visium lung sections ($4$ sections from $3$ official mice) on separate exposure scales: top track displays individual focal-mouse contrasts (Mouse~4 $+0.97$, Mouse~7 $+2.97\,\text{SD}$) and the two-mouse pooled \emph{Tgfbr2} KO island adjacency contrast ($16$ versus $83$ eligible control islands out of $91$ total in Mice~4 and~7; $+3.57\,\text{SD}$, descriptive normal-reference 95\% CI $[2.33, 4.82]$); bottom track displays individual mouse audit slopes (Mouse~4 $+0.501$, Mouse~5 $+0.374$, Mouse~7 $+1.030$) alongside the three-mouse grouped observational SpatialCausal 1-SD sender-score slope ($n = 2,748$ perilesional spots; $+0.661\,\text{SD}$ per sender SD, $t_2$ 95\% CI $[0.15, 1.17]$, $P = 0.031$, shaded LOMO band $+0.464\text{--}+0.789$).}
\label{fig:fig5}
\end{figure}

In PerturbMulti, hepatocyte knockouts mainly altered cell-intrinsic programs without measurable spillover onto neighboring liver macrophages (Kupffer cells) or endothelial cells (Supplementary Table~S5). To test neighbor-driven immune remodeling in vivo, we analyzed the Perturb-map mouse lung adenocarcinoma CRISPR screen profiled by multiplexed immunohistochemical staining (MICSSS; \textbf{Fig.~\ref{fig:fig5}A,B})~\cite{Dhainaut2022PerturbMap}. This dataset spans $2,192$ clonal tumor lesions across $41$ lung lobes in eight mice, where each clone expresses a protein barcode identifying one of $35$ library genes (including neutral \emph{F8} control lesions). We paired segmented lesion polygons with radial shells scaled by lesion radius $R$ to separate an intratumoral zone ($0.1 R\text{--}1.0 R$) from an exterior host ring ($1.0 R\text{--}1.1 R$; \textbf{Fig.~\ref{fig:fig5}A,B}). Relative to lobe-matched \emph{F8} controls (standardized in lesion-density SD units), three positive immune benchmarks produced sharply opposing remodeling patterns (\textbf{Fig.~\ref{fig:fig5}A} and Supplementary Table~S5). Deleting \emph{Socs1} elevated exterior host $\text{CD8}^+$ ($+0.284\,\text{SD}$) and total T-cell density ($+0.267\,\text{SD}$) alongside intratumoral T-cell enrichment ($+0.297\,\text{SD}$), staying positive when dropping any single mouse. Conversely, deleting \emph{Tgfbr2} depleted intratumoral T cells ($-0.572\,\text{SD}$) while recruiting an exterior $\text{CD11b}^+$ myeloid cuff ($+0.399\,\text{SD}$). Deleting \emph{B2m} lowered intratumoral $\text{CD8}^+$ T cells ($-0.384\,\text{SD}$) without shifting exterior host $\text{CD8}^+$ density. Paired within-mouse radial profiles of total T cells revealed a sharp divergence directly across the lesion border (\textbf{Fig.~\ref{fig:fig5}B}): density rose into the exterior host ring in $7/8$ \emph{Tgfbr2}-knockout mice---consistent with peripheral accumulation---versus $0/8$ \emph{Socs1}-knockout mice.

We next ran an exploratory test of whether knockout lesions alter immune infiltration in neighboring receiver clones not carrying the focal knockout (\textbf{Fig.~\ref{fig:fig5}C}, shown alongside the null PerturbMulti liver bystander contrast, and Supplementary Table~S5). Using an inverse-probability-weighted comparison standardized by each receiver clone's total perturbed-neighbor count (H\'ajek estimator) over polygon-boundary distances, we controlled for local clone packing within $75\,\mu\text{m}$ or $125\,\mu\text{m}$. Compared with clones bordering a seven-gene neutral control pool (Methods), clones bordering \emph{Tgfbr2}-knockout lesions showed nominally lower intratumoral total T cells within $75\,\mu\text{m}$ ($\widehat{\tau}_{g,h}^{\mathrm{spill}} = -0.175\,\text{SD}$ for knockout $g$ and immune readout $h$). They also showed nominally lower $\text{CD4}^+$ T cells within $125\,\mu\text{m}$, whereas clones bordering \emph{Socs1} lesions within $75\,\mu\text{m}$ showed wide uncertainty spanning both directions ($-0.065\,\text{SD}$; Fig.~\ref{fig:fig5}C). Across all $16$ primary gene-by-marker-by-radius spillover tests, however, no contrast survived multiple-testing correction (minimum Benjamini--Hochberg $q = 0.320$). Both \emph{F8}-only control comparisons and direct within-lobe comparisons of \emph{Tgfbr2} against \emph{Socs1} clones were likewise non-significant (Supplementary Table~S5), leaving these inter-clonal estimates exploratory.

We also examined paired Visium lung sections ($7,627$ spots across four sections from three mice) aligned to clonal knockout-island maps (\textbf{Fig.~\ref{fig:fig5}D} and Methods). Because \emph{Tgfbr2} deletion disrupts TGF-$\beta$ receptor signaling inside tumor clones and is hypothesized to remodel the perilesional stroma, we tested whether non-lesion spots adjoining \emph{Tgfbr2}-knockout islands elevated TGF-$\beta$ pathway-program expression relative to spots adjoining control islands. In both mice carrying focal \emph{Tgfbr2} islands, adjoining non-lesion spots showed elevated TGF-$\beta$ pathway-program expression individually and when pooled ($+3.57\,\text{SD}$ on the pooled variance scale; \textbf{Fig.~\ref{fig:fig5}D} and Supplementary Table~S5). That positive direction agreed with our three-mouse observational SpatialCausal DML slope relating perilesional TGF-$\beta$ pathway-program expression to neighboring spot TGF-$\beta$ pathway state ($+0.661\,\text{SD}$ per sender SD, $t_2$ $P = 0.031$). That slope stayed positive when dropping any single mouse (\textbf{Fig.~\ref{fig:fig5}D}). Animal replication remains small, however, and the two contrasts operate on distinct exposure scales (binary knockout-island adjacency versus a continuous pathway score).

To test whether newer sequencing-based spatial CRISPR platforms supply enough clean controls for spillover inference, we audited two public datasets (\textbf{Extended Data Fig.~\ref{fig:ed1}} and Supplementary Table~S5). Each section was checked against a minimum floor of $10$ clean control-only units carrying neutral guides alone. In Shen brain Stereo-seq Spatial Perturb-seq~\cite{Shen2026SpatialPerturbSeq}, a low retained single-guide cell fraction ($1.6\%$, reflecting deliberately sparse editing) left fewer than $10$ single-guide neutral safe-harbor control cells on two of three chips. Across all $14$ deposited Baysoy Perturb-DBiT guide-count files~\cite{Baysoy2026PerturbDBiT}, multi-guide overlap within spatial pixels left $13/14$ ($92.9\%$) files below $10$ clean control pixels. Only one library cleared the count floor (\textbf{Extended Data Fig.~\ref{fig:ed1}A}; accession details in Methods), and its downstream spillover suitability remains unevaluated.

\subsection*{External RCC replication, breast cancer, and 35-patient colorectal cancer evaluation}

\begin{figure}[t!]
\centering
\includegraphics[width=\textwidth]{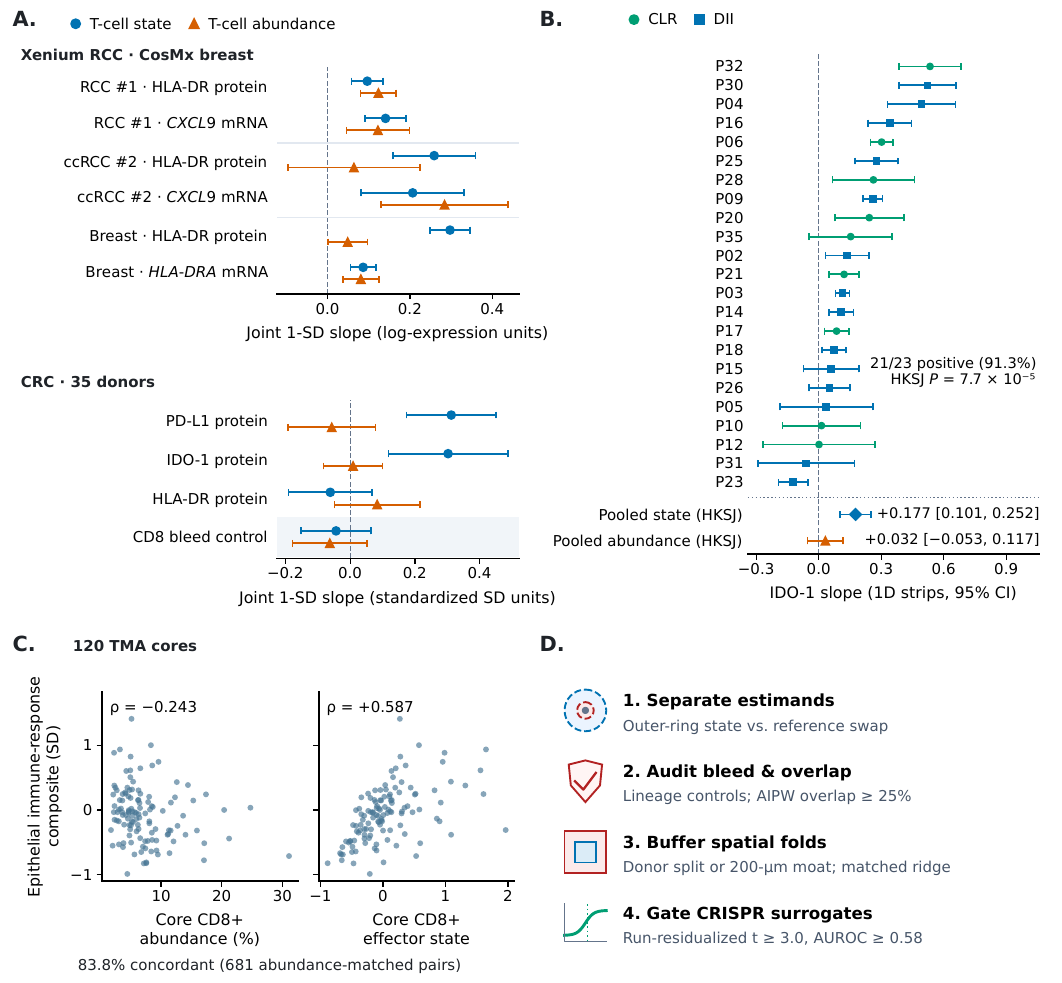}
\caption{\textbf{Multi-platform and 35-patient evaluation of neighboring T-cell-state associations with epithelial immune-response markers.}
\textbf{A.} Unit-separated joint 1-SD partial slopes ($\pm 1.96$ spatial-block or 35-donor cluster s.e.) of outer-ring T-cell functional state (blue circles) versus T-cell abundance (vermilion triangles): top sub-panel shows log-expression units across discovery Xenium RCC \#1 ($n = 57,777$ receivers, $246$ blocks), replication Xenium ccRCC \#2 ($n = 35,187$ receivers, $206$ blocks), and CosMx breast carcinoma ($n = 17,006$ FOV-interior receivers, $270$ blocks); bottom sub-panel shows standardized SD units across Sch\"urch human CRC CODEX ($n = 22,824$ core-interior receivers across $N = 35$ patients, 5-fold donor-grouped cross-fitting; CD8 bleed control shaded gray).
\textbf{B.} Complete donor-level forest plot of within-patient $\text{CD8}^+$ state slopes on tumor IDO-1 protein across all $n = 23$ individually evaluable CRC patients using one-dimensional contiguous spatial strips ($21/23$ [$91.3\%$] positive; green circles, Crohn's-like reaction [CLR]; blue squares, diffuse inflammatory infiltration [DII]; error bars, finite-cluster $t$ 95\% CI), with Hartung--Knapp--Sidik--Jonkman (HKSJ) random-effects summaries for state (blue diamond; $+0.177\,\text{SD}$, 95\% CI $[+0.101, +0.252]$, $P = 7.7 \times 10^{-5}$) and abundance (vermilion triangle; $+0.032\,\text{SD}$, 95\% CI $[-0.053, +0.117]$, $P = 0.448$). All $12$ individually non-evaluable donors are included in the $35$-donor pooled and within-core fits.
\textbf{C.} Paired core-level scatterplots of the epithelial immune-response composite (mean standardized HLA-DR, PD-L1, and IDO-1) across $n = 120$ TMA cores ($35$ patients) against core mean ring $\text{CD8}^+$ abundance (left, Spearman $\rho = -0.243$) versus core mean $\text{CD8}^+$ effector state (right, $\rho = +0.587$). Footer notes $83.8\%$ concordance across $681$ cross-patient abundance-matched core pairs.
\textbf{D.} Four-step practitioner workflow for separating neighboring-cell state from abundance and boundary bleed, culminating in run-residualized CRISPR surrogate gating ($t \ge 3.0$, $\text{AUROC} \ge 0.58$).}
\label{fig:fig6}
\end{figure}

We next tested whether neighboring T-cell effector state generalizes across external human tumor specimens, spatial platforms, and multi-donor tissue microarrays (\textbf{Fig.~\ref{fig:fig6}A}). First, we locked the discovery ring radii, covariates, and five-marker $\text{CD8}^+$ effector score on a second 10x Genomics Xenium FFPE clear-cell RCC specimen (ccRCC \#2; distinct experiment identifier, no patient IDs in public metadata). From $690,322$ raw segmentations, gating on the clear-cell carcinoma marker CA9 yielded $35,187$ eligible $\text{CA9}^+$ tumor receivers (\textbf{Extended Data Fig.~\ref{fig:ed3}C} and Supplementary Table~S8). Across all five choices of replaced neighbor cell type, outer-ring $\text{CD8}^+$ state replicated strongly on tumor HLA-DR protein ($+0.259$ log units against the endothelial reference, $P = 9.0 \times 10^{-7}$), matching cross-validated ridge. State also showed concordant positive slopes on \emph{CXCL9}, \emph{CXCL10}, \emph{IRF1}, and PD-L1 protein (\textbf{Fig.~\ref{fig:fig6}A} and Supplementary Table~S8). By contrast, T-cell abundance depended on the replaced reference---non-significant against endothelial, myeloid, and non-CD8 T-cell baselines, positive against tumor or fibroblast baselines---and absorbed strong CD8A protein bleed in every fit (Supplementary Table~S8). The HLA-DR state slope held under RNA-only senders with multi-marker bleed adjustment ($+0.220$), single-exposure matched ridge, and a full $75\,\mu\text{m}$ border guard. It also persisted across all nine inner-by-outer radius combinations in single-exposure fits, with non-significant CD8A bleed across every combination (\textbf{Extended Data Fig.~\ref{fig:ed3}C,D}). Cell-type definition also mattered: replacing $\text{CA9}^+$ carcinoma gating with the broader RCC \#1 epithelial label sharply attenuated the single-exposure slope (from $+0.160$ to $+0.029$), consistent with diluting tumor cells with normal kidney tubules. Modest residual CD3E and CD45 signal also persisted on tumor cells across radii (Supplementary Table~S8), showing why multi-marker bleed audits remain essential.

Second, on CosMx human breast carcinoma ($17,006$ tumor receivers away from rectangular field-of-view [FOV] tile seams, out of $83,564$ cells), CosMx annotates total T cells rather than $\text{CD8}^+$ subsets. We therefore scored total T-cell effector state across six markers (Granzyme~A and PD-1 proteins plus \emph{GZMB}, \emph{IFNG}, \emph{PRF1}, and \emph{CCL5} mRNA; Methods). Across all four choices of replaced neighbor cell type, outer-ring T-cell state tracked epithelial HLA-DR protein ($+0.297\text{--}+0.301$ log units) and \emph{HLA-DRA} mRNA stably (\textbf{Fig.~\ref{fig:fig6}A}, \textbf{Extended Data Fig.~\ref{fig:ed2}A}, and Supplementary Table~S6). Total T-cell abundance slopes again depended on the replaced reference, staying near zero against myeloid and B-cell baselines while turning positive against fibroblasts and endothelial cells. The HLA-DR state slope persisted under both tissue-edge and strict per-FOV tile-seam guards. However, jointly switching to the four mRNA-only sender markers and adjusting for receiver CD3 and CD45 protein bleed attenuated the slope to $+0.036$ and rendered it statistically inconclusive (Supplementary Table~S6), highlighting sensitivity to marker choice and residual protein bleed.

Third, we evaluated the Sch\"urch $35$-patient colorectal cancer (CRC) CODEX atlas spanning $140$ tissue-microarray (TMA) cores ($22,824$ core-interior tumor receivers across all donors)~\cite{Schurch2020CRC,Schurch2020Mendeley}. Donor-grouped cross-fitting again exposed severe overlap loss for the combined abundance-and-state score ($16.5\%$ retained versus $92.3\%$ for ring state; Supplementary Table~S7). Because CODEX measures proteins only, we scored standardized protein outcomes (SD units) against a five-marker $\text{CD8}^+$ activation-and-effector index (Granzyme~B, PD-1, LAG-3, ICOS, and T-bet). In the pooled joint model, ring state tracked PD-L1 ($+0.312\,\text{SD}$), IDO-1 ($+0.302\,\text{SD}$), and Ki-67, but not HLA-DR (\textbf{Fig.~\ref{fig:fig6}A} and Supplementary Table~S7). Abundance stayed near zero on PD-L1 and IDO-1, and receiver CD8 bleed stayed negative, though receiver CD3 reached $+0.253\,\text{SD}$. Pooled PD-L1 and IDO-1 slopes held under edge guards, matched ridge, models omitting contact covariates, and the original authors' gated effector labels. Adding $\text{CD8}^+$ state beyond composition also raised donor-held-out predictive $R^2$ on PD-L1 ($+5.46\text{--}9.20$ percentage points) and IDO-1 ($+5.62\text{--}5.82$ points), while slightly lowering HLA-DR (Supplementary Table~S7).

To test whether these links hold \emph{within} individual tumor cores rather than reflecting between-core differences, we subtracted each core's mean from outcomes, exposures, their interaction, and covariates before donor-held-out fitting (\textbf{Extended Data Fig.~\ref{fig:ed2}B} and Supplementary Table~S7). Core centering separated the marker responses. Epithelial IDO-1 stayed strongly positive across every specification: within-core fitting ($+0.154\,\text{SD}$, $P = 4.2 \times 10^{-5}$), receiver CD8/CD3/CD45 bleed adjustment, and a wider $35\text{--}100\,\mu\text{m}$ ring that retains more receivers meeting the two-sender minimum (\textbf{Extended Data Fig.~\ref{fig:ed2}B}). By contrast, pooled PD-L1 attenuated sharply after core centering ($+0.038\,\text{SD}$) and lost significance under bleed control and on the wider ring, consistent with substantial between-core heterogeneity. Conversely, core centering \emph{unmasked} a positive within-core HLA-DR association ($+0.101\,\text{SD}$) that persisted under bleed control and on the wider ring. In a separate pooled sensitivity fit using cytotoxic Granzyme~B alone (omitting checkpoint markers), IDO-1 and HLA-DR were likewise positive whereas PD-L1 was non-significant (Supplementary Table~S7).

Within-patient spatial models further confirmed IDO-1's individual-level consistency across both histological immune subtypes (\textbf{Fig.~\ref{fig:fig6}B}). Because two-dimensional buffered blocks leave too few cells per fold on $0.6\,\text{mm}$ cores, individual-donor fits sorted blocks along the longest axis into three one-dimensional contiguous strips with a $170\,\mu\text{m}$ buffer (Methods). That splitter qualified $23$ of $35$ donors ($9/17$ with organized Crohn's-like lymphoid follicles [CLR] and $14/18$ with diffuse inflammatory infiltration [DII]). The remaining $12$ donors fell below receiver or post-buffering fold minimums while staying in all pooled and centered fits (Supplementary Table~S7). Among evaluable patients, $\text{CD8}^+$ state slopes on IDO-1 were positive in $21/23$ donors ($91.3\%$), with a small-sample random-effects mean of $+0.177\,\text{SD}$ ($P = 7.7 \times 10^{-5}$; \textbf{Fig.~\ref{fig:fig6}B}). By contrast, abundance stayed near zero and within-patient PD-L1 was non-significant (Supplementary Table~S7). Across $120$ evaluable cores, an epithelial immune-response composite (averaging standardized HLA-DR, PD-L1, and IDO-1) correlated \emph{negatively} with ring $\text{CD8}^+$ fraction ($\rho = -0.243$), whereas mean effector state correlated \emph{positively} ($\rho = +0.587$). Higher-state cores scored higher in $83.8\%$ of abundance-matched cross-patient pairs (\textbf{Fig.~\ref{fig:fig6}C}). Together, these human and perturbation benchmarks inform the four-step practitioner workflow summarized in \textbf{Fig.~\ref{fig:fig6}D}.

\section*{Discussion}

In intact tumors, epithelial antigen presentation and immune-checkpoint expression depend not only on how many T cells infiltrate a microregion, but on the functional state of those neighboring T cells. Standard spatial analyses routinely blur this distinction with cell-type abundance and lateral bleed. SpatialCausal makes this distinction explicit, separating shifts in existing neighbor state from replacing one named neighbor cell type with another, and pairing them with checks for background overlap, lateral measurement bleed, and spatial dependence. Across four human tumor cohorts spanning three cancers, separating state from replacement changes both biological interpretation and tumor-region ranking compared with T-cell density alone. The most robust human signals link neighboring $\text{CD8}^+$ effector state to epithelial HLA-DR across both Xenium renal specimens and to epithelial IDO-1 across pooled, within-core, bleed-adjusted, and $23$-patient colorectal analyses ($21/23$ [$91.3\%$] positive). By contrast, CosMx breast HLA-DR attenuates relative to the protein-plus-RNA fit under RNA-only bleed adjustment. Centering each colorectal core separates local IDO-1 coupling from whole-core PD-L1 variation and unmasks a positive within-core HLA-DR association. These state links hold even in colorectal cores where T-cell abundance alone correlates negatively with epithelial immune activation or absorbs lateral CD8 antibody bleed.

Our simulations and human benchmarks also clarify what drives accuracy in practice. Across $2,000$ simulated tissues and four human cohorts, the largest gains come from clean target definition and accurate spatial uncertainty estimation rather than nonlinear model complexity. Three design choices drive the main cuts in bias and false-positive calls: separating cell-type replacement from outer-ring state, retaining touching receivers to avoid collider bias, and using shifted spatial-block standard errors. Physical spatial buffers additionally guarantee zero shared senders between training and evaluation folds. On the same outer-ring target under positive signaling (W1), buffered cross-validated ridge DML outperforms boosted-tree DML on $95\%$ interval coverage ($93.2\%$ versus $77.6\%$). Direct matched ridge---single-step linear ridge regression on the same outer-ring exposure and covariates ($96.0\%$ coverage)---closely tracks DML slopes in both renal and colorectal tumors. Matched ridge thus serves as a transparent linear baseline, whereas DML provides cross-fitted flexible covariate adjustment and background-overlap checks when nonlinear confounding is a concern.

These findings also place SpatialCausal relative to existing communication and niche tools. Native ligand--receptor methods such as CellChat, LIANA+, SpatialDM, and COMMOT target cluster co-expression or global ligand transport~\cite{Jin2021CellChat,Jin2025CellChatV2,Dimitrov2024LIANA,Cang2023COMMOT,Li2023SpatialDM}. In our $240$-pair benchmark, both full-disk and outer-ring RNA-only SpatialCausal ranking scores showed lower abundance correlation than COMMOT with no detected difference in protein-support AUROC relative to COMMOT. All tools transferred poorly across platforms, consistent with cell-type pooling and boundary-bleed artifacts~\cite{Bilous2026SPLIT,asiaee2026context} and similar cross-modality limits observed in proteomic extracellular-vesicle signaling studies~\cite{asiaee2026evchat}. Existing neighborhood and graph models---spanning multi-view regression~\cite{Tanevski2022MISTy}, niche and graph representations~\cite{Fischer2023NCEM,Zhu2024Spacia,Agrawal2024NiCo,Fischer2025NicheCompass,Reshef2026VIMA,Zhao2026SPER}, and neural perturbation or counterfactual predictors~\cite{Megas2026Celcomen,Ji2026CauSTI,Anzum2026Counterfactual}---can adopt our outer-ring split, overlap gates, and buffered splitting directly.

Integrating spatial CRISPR screens highlights three methodological rules for perturbation benchmarking in intact tissue~\cite{Dong2023CINEMAOT,AhlmannEltze2025Linear,Lyu2026SourceGeometry}. First, reporting eligibility, gate pass counts, issued control calls, and error rates among accepted calls separately prevents low sample sizes or withholding all estimates from masquerading as true selectivity. Second, on PerturbMulti's 209-gene panel~\cite{Saunders2025PerturbMulti}, most knockouts lack a strong mRNA footprint, and evaluation rests on one mouse cohort. Propagating validation-run shift uncertainty via the delta method accounts for gating-shift error, while resampling by perturbed gene treats each knockout gene---rather than each protein readout---as the independent unit. Third, experimental inference must honor biological replication units and multiple testing. Perturb-map MICSSS provides eight mice across $41$ lobes for direct clonal contrasts and radial profiles. By contrast, its $16$-test inter-clonal spillover benchmark remains exploratory, with no hits passing multiple-testing correction or direct within-lobe comparisons of \emph{Tgfbr2} against \emph{Socs1} lesions~\cite{Dhainaut2022PerturbMap}. Paired Visium spans four sections from three animals (two carrying focal \emph{Tgfbr2} islands), making it a directional check across distinct exposure scales rather than a quantitative slope calibration.

Several limitations bound our study. First, true paracrine signaling and an unmeasured shared tissue field can yield the same conditional observational distribution on a single static slide (Proposition~2 in Supplementary Note~1). This equivalence holds for both a $20\,\mu\text{m}$ micro-niche (W8) and a broader $150\,\mu\text{m}$ gradient, and lateral bleed extending past $15\,\mu\text{m}$ into the outer ring also inflates false calls. Human tumor slopes therefore represent composition-adjusted associations unless anchored by targeted perturbations, hidden-confounder causal-discovery methods, or sensitivity bounds for unmeasured confounding (each of which introduces its own identification assumptions)~\cite{Cinelli2020Sensitivity,asiaee2025causal}. Second, on single slides, shifted-block null false-call rates under spatial clustering (W2) remain more than twice the $5\%$ nominal rate ($10.8\%$). Positive-signal coverage also declines at longer spatial correlation length scales $\ell$ ($88.5\%$ at $\ell = 150\,\mu\text{m}$ and $79.0\%\text{--}82.5\%$ at $\ell = 300\,\mu\text{m}$), reinforcing donor-level splitting whenever multiple specimens exist. Third, differences across renal, breast, and colorectal cohorts reflect tissue origin alongside platform, marker panel, tumor-cell gating, and the markers defining T-cell state. Our locked second Xenium ccRCC replication holds platform and score fixed within renal cancer (distinct experiment identifiers, no public patient IDs), whereas matched-platform cross-cancer comparisons remain a priority and RNA-only bleed adjustment attenuates CosMx breast HLA-DR. Fourth, two-dimensional sections truncate three-dimensional neighborhoods and can retain residual cross-lineage fluorescence. Examples include bright PanCK signal leaking onto myeloid cells across tumor nests in RCC \#1 and residual CD3/CD3E or CD45 signal in CosMx breast, ccRCC \#2, and pooled CRC. Finally, sparse guide capture in Stereo-seq Spatial Perturb-seq ($2/3$ chips below $10$)~\cite{Shen2026SpatialPerturbSeq} and multi-guide pixel overlap in Perturb-DBiT ($13/14$ files below $10$; one library clears the floor)~\cite{Baysoy2026PerturbDBiT} limit clean control counts.

For researchers analyzing spatial omics atlases, we recommend four concrete practices (\textbf{Fig.~\ref{fig:fig6}D}). First, separate reference-specific abundance slopes from $15\text{--}75\,\mu\text{m}$ outer-ring state on the same receiver cohort rather than multiplying abundance and state together. Second, retain touching receivers in the primary cohort, pairing contact-adjusted and contact-omitted checks to guard against collider bias. Pair those fits with edge guards equal to one full outer radius ($75\,\mu\text{m}$), lineage-negative bleed markers, and at least $25\%$ retained background overlap between the top and bottom exposure thirds for AIPW contrasts. Third, replace random cell-level splits with donor-grouped or physically buffered spatial splitting, reporting matched cross-validated ridge alongside DML as a linear baseline. Fourth, filter CRISPR mRNA surrogates on held-out runs, propagate gating-shift uncertainty, and standardize spillover by each unit's total count of perturbed neighbors. Together, SpatialCausal provides a transparent statistical framework, self-contained software package, and multi-cohort benchmark for dissecting intercellular state coupling in intact tissues.

\section*{Methods}

\subsection*{Spatial neighborhood decomposition and estimands}

Consider $N$ segmented cells or spatial capture units indexed by $i \in \{1, \dots, N\}$ across biological specimens $m(i) \in \{1, \dots, M\}$, with physical coordinates $\mathbf{x}_i \in \R^2$ (in micrometers), random discrete cell-type label $C_i \in \{1, \dots, K\}$, sender functional state mark $Z_i \in \R$ defined on a fixed sender cell type $s \in \{1, \dots, K\}$, exposure- and outcome-blind baseline receiver covariates $\mathbf{L}_i \in \R^p$ (such as log cell area, nuclear stain intensity, segmentation modality, and total transcript capture depth), and receiver phenotype $Y_i \in \R$ measured on a fixed target receiver cell type $r \in \{1, \dots, K\}$. Throughout, uppercase letters ($C_i, Z_i, Y_i$) denote cell-level random variables, while lowercase $k, s, r, k_0 \in \{1, \dots, K\}$ denote fixed cell-type indices. Given operational inner radius $r_{\mathrm{in}}$ and outer radius $r_{\mathrm{out}}$ ($0 < r_{\mathrm{in}} < r_{\mathrm{out}}$; default $r_{\mathrm{in}} = 15\,\mu\text{m}$, $r_{\mathrm{out}} = 75\,\mu\text{m}$), each receiver's within-specimen contact zone and outer ring are $\mathcal{N}_i^{\mathrm{contact}} = \{j \neq i : m(j)=m(i),\; \|\mathbf{x}_j - \mathbf{x}_i\|_2 \le r_{\mathrm{in}}\}$ and $\mathcal{N}_i^{\mathrm{ring}} = \{j : m(j)=m(i),\; r_{\mathrm{in}} < \|\mathbf{x}_j - \mathbf{x}_i\|_2 \le r_{\mathrm{out}}\}$. For zone $z \in \{\mathrm{ring}, \mathrm{contact}\}$, let $\mathcal{N}_{i,k}^z = \{j \in \mathcal{N}_i^z : C_j = k\}$ with counts $n_i^z = |\mathcal{N}_i^z|$ and $n_{i,k}^z = |\mathcal{N}_{i,k}^z|$, and let $\pi_{i,k} = n_{i,k}^{\mathrm{ring}} / \max(n_i^{\mathrm{ring}}, 1)$ denote the closed outer-ring composition vector $\bm{\pi}_i = (\pi_{i,1}, \dots, \pi_{i,K})^\top$ on the $(K-1)$-simplex $\Delta^{K-1}$ ($\sum_{k=1}^K \pi_{i,k} = 1$). On the common population of ring-eligible receivers $\mathcal{I}_{\mathrm{elig}} = \{i : C_i = r,\; n_i^{\mathrm{ring}} \ge n_{\min},\; n_{i,s}^{\mathrm{ring}} \ge s_{\min}\}$, the conditional outer-ring and contact-zone mean sender states among lineage-$s$ neighbors are
\begin{equation}
\bar{Z}_{i,s}^{\mathrm{ring}} = \frac{1}{n_{i,s}^{\mathrm{ring}}} \sum_{j \in \mathcal{N}_{i,s}^{\mathrm{ring}}} Z_j, \qquad
\bar{Z}_{i,s}^{\mathrm{contact}} = \begin{cases} \frac{1}{n_{i,s}^{\mathrm{contact}}} \sum_{j \in \mathcal{N}_{i,s}^{\mathrm{contact}}} Z_j, & n_{i,s}^{\mathrm{contact}} > 0, \\ 0, & n_{i,s}^{\mathrm{contact}} = 0. \end{cases}
\label{eq:ring_decomp}
\end{equation}

Because $\sum_{k=1}^K \pi_{i,k} = 1$ on $\mathcal{I}_{\mathrm{elig}}$, shifting $\pi_{i,s}$ while holding all other proportions fixed exits $\Delta^{K-1}$, and conflated product exposures $E_i = \pi_{i,s} \bar{Z}_{i,s}^{\mathrm{ring,shift}}$ (where $\bar{Z}_{i,s}^{\mathrm{ring,shift}}$ shifts the ring-mean state to non-negative values) lose observational support whenever composition predicts sender density (Supplementary Note~1). For an explicit displaced reference cell type $k_0 \neq s$, define the bystander lineage index set $\mathcal{O} = \{1, \dots, K\} \setminus \{s, k_0\}$ and bystander proportion vector $\bm{\pi}_{i,\mathcal{O}} = (\pi_{i,k})_{k \in \mathcal{O}}$. The state-shift and reference-swap adjustment sets are
\begin{equation}
\mathbf{H}_i^{\mathrm{state}} = \big(\mathbf{L}_i,\; \bm{\pi}_i,\; n_{i,s}^{\mathrm{ring}},\; n_{i,s}^{\mathrm{contact}},\; \bar{Z}_{i,s}^{\mathrm{contact}}\big), \qquad
\mathbf{H}_i^{\mathrm{swap}} = \big(\mathbf{L}_i,\; \bm{\pi}_{i,\mathcal{O}},\; n_{i,s}^{\mathrm{contact}},\; \bar{Z}_{i,s}^{\mathrm{contact}}\big).
\label{eq:adj_sets}
\end{equation}
Holding $\bm{\pi}_{i,\mathcal{O}}$ fixed locks the combined share $\pi_{i,s} + \pi_{i,k_0}$ on the closed composition simplex (a compositional share swap, without conditioning on total ring cell count $n_i^{\mathrm{ring}}$), so any increase in $\pi_{i,s}$ represents a one-for-one proportion replacement of reference lineage $k_0$ by sender lineage $s$. Defining $\mu_{\mathrm{state}}(a, \mathbf{h}) = \E[Y_i \mid \bar{Z}_{i,s}^{\mathrm{ring}} = a, \mathbf{H}_i^{\mathrm{state}} = \mathbf{h}]$ and $\mu_{\mathrm{swap}}(p, \mathbf{h}) = \E[Y_i \mid \pi_{i,s} = p, \mathbf{H}_i^{\mathrm{swap}} = \mathbf{h}]$ with feasible simplex transfer $\delta_i = \min(\delta, \pi_{i,k_0})$ ($\delta > 0$) yields two modified treatment policy functionals~\cite{HaneuseRotnitzky2013,Diaz2023MTP} under consistency, conditional exchangeability, adequate neighborhood exposure mapping, and absolute continuity of the shifted intervention distribution with respect to the observed joint distribution~\cite{HudgensHalloran2008Interference,Forastiere2021Interference,Leung2022ANI}:
\begin{align}
\tau_{\mathrm{state}}(\Delta) &= \E_{\mathcal{I}_{\mathrm{elig}}}\!\Big[\mu_{\mathrm{state}}\big(\bar{Z}_{i,s}^{\mathrm{ring}} + \Delta, \mathbf{H}_i^{\mathrm{state}}\big) - \mu_{\mathrm{state}}\big(\bar{Z}_{i,s}^{\mathrm{ring}}, \mathbf{H}_i^{\mathrm{state}}\big)\Big], \label{eq:tau_state} \\
\tau_{\mathrm{swap}}(\delta; k_0 \to s) &= \E_{\mathcal{I}_{\mathrm{elig}}}\!\Big[\mu_{\mathrm{swap}}\big(\pi_{i,s} + \delta_i, \mathbf{H}_i^{\mathrm{swap}}\big) - \mu_{\mathrm{swap}}\big(\pi_{i,s}, \mathbf{H}_i^{\mathrm{swap}}\big)\Big]. \label{eq:tau_abund}
\end{align}
Equation~\eqref{eq:tau_state} represents a shift in mean outer-ring sender state by $\Delta$ at fixed cellular composition, whereas equation~\eqref{eq:tau_abund} represents a simplex-preserving shift replacing up to fraction $\delta$ of reference lineage $k_0$ with sender lineage $s$ (Supplementary Note~1 distinguishes simplex feasibility from observational support and shows how clipped finite replacements differ from local partial slopes).

In estimation, our joint abundance-and-state decomposition standardizes $A_i^{\mathrm{state}} = (\bar{Z}_{i,s}^{\mathrm{ring}} - \bar{Z}_s) / \mathrm{sd}(\bar{Z}_s^{\mathrm{ring}})$, $A_i^{\mathrm{share}} = (\pi_{i,s} - \bar{\pi}_s) / \mathrm{sd}(\pi_s)$, and their interaction $A_i^{\mathrm{state}} A_i^{\mathrm{share}}$ on $\mathcal{I}_{\mathrm{elig}}$, residualizes $\mathbf{A}_i = (A_i^{\mathrm{state}}, A_i^{\mathrm{share}}, A_i^{\mathrm{state}} A_i^{\mathrm{share}})^\top$ and $Y_i$ on $\mathbf{H}_i^{\mathrm{swap}}$ via spatially buffered cross-fitting, and solves the Neyman-orthogonal moment equation $\E[\tilde{\mathbf{A}}_i (\tilde{Y}_i - \tilde{\mathbf{A}}_i^\top \bm{\beta})] = \mathbf{0}$~\cite{Chernozhukov2018DML}, where $\bm{\beta} = (\beta_{\mathrm{state}}, \beta_{\mathrm{abund}}, \beta_{\mathrm{int}})^\top$. Under this interaction model, the state contrast is proportional to $\beta_{\mathrm{state}} + \beta_{\mathrm{int}} A_i^{\mathrm{share}}$ and the controlled-state abundance contrast is proportional to $\beta_{\mathrm{abund}} + \beta_{\mathrm{int}} A_i^{\mathrm{state}}$, so main coefficients $(\hat{\beta}_{\mathrm{state}}, \hat{\beta}_{\mathrm{abund}})$ represent slopes evaluated at the sample mean of the other exposure (Supplementary Note~1). When comparing restricted subsets (such as zero-contact receivers) against the full cohort, we report both raw-unit slopes and slopes standardized by the common full-cohort exposure SD to separate true selection-collider bias from within-subset exposure-variance shrinkage (Corollary~1 in Supplementary Note~1). Receiver-wise conditional equivalence under an unmeasured Gaussian random field $U(\mathbf{x})$ at length scale $\ell_U \in [r_{\mathrm{in}}, r_{\mathrm{out}}]$ is established in Proposition~2 of Supplementary Note~1.

\subsection*{Spatially buffered cross-fitting, matched ridge, and cluster-robust inference}

Random cell-level $K$-fold cross-fitting leaks spatially autocorrelated residuals across adjacent training and test cells~\cite{Roberts2017BlockCV}. SpatialCausal selects its splitting strategy deterministically by cohort structure without falling back to random cell shuffling (Supplementary Note~4):
\begin{enumerate}
    \item \textbf{Multi-specimen and multi-donor cohorts ($\ge 3$ specimens with $\ge 30$ eligible test receivers):} Receivers are partitioned by whole specimen or donor $m(i)$, ensuring zero cells from a held-out donor or section enter nuisance training.
    \item \textbf{Single-specimen or two-specimen tissue maps:} Each specimen is tessellated into two-dimensional spatial blocks $b_i$ of width $B_{\mathrm{block}}$ ($500\,\mu\text{m}$ default in Xenium RCC \#1 and ccRCC \#2; $300\,\mu\text{m}$ in CosMx breast) assigned to $F$ interleaved folds; for individual $0.6\,\text{mm}$ CRC TMA cores where 2D interleaving leaves insufficient post-purge training cells, $180\,\mu\text{m}$ blocks are sorted along the longest axis into $F = 3$ contiguous one-dimensional strips. For each held-out fold $f \in \{1, \dots, F\}$, every candidate training receiver $j$ within physical distance
    \begin{equation}
    \|\mathbf{x}_j - \mathbf{x}_i\|_2 \le 2 r_{\mathrm{out}} + r_{\mathrm{buf}} \quad \text{for any } i \in \mathcal{I}_{\mathrm{test},f}, \; m(j)=m(i)
    \label{eq:buffer}
    \end{equation}
    is purged from fold $f$'s training set ($200\,\mu\text{m}$ default purge; $190\,\mu\text{m}$ in CosMx breast; $170\,\mu\text{m}$ within individual CRC donors), guaranteeing that training and test outer rings share zero sender cells.
\end{enumerate}
Nuisance regressions are fitted with cross-validated ridge regression (the calibrated default for single-slide spatial inference) and benchmarked against histogram gradient-boosted regression trees and a direct (non-orthogonal) composition-adjusted matched-ridge regression of $Y_i$ on the exposure and corresponding adjustment set targeting the identical outer-ring estimand. Given centered $d$-dimensional orthogonal influence scores $\tilde{\bm{\psi}}_i = \hat{\mathbf{Q}}^{-1} \tilde{\mathbf{A}}_i (\tilde{Y}_i - \tilde{\mathbf{A}}_i^\top \hat{\bm{\beta}})$ (where $\hat{\mathbf{Q}} = N^{-1}\sum_{i=1}^N \tilde{\mathbf{A}}_i \tilde{\mathbf{A}}_i^\top$) across $N$ receivers partitioned into $G$ spatial blocks or biological specimens $\mathcal{G}_1, \dots, \mathcal{G}_G$, covariance is estimated via the small-sample-scaled Liang--Zeger sandwich estimator~\cite{LiangZeger1986}
\begin{equation}
\hat{\bm{\Sigma}} = \frac{G}{G - 1} \cdot \frac{1}{N^2} \sum_{c=1}^G \left(\sum_{i \in \mathcal{G}_c} \tilde{\bm{\psi}}_i\right)\left(\sum_{i \in \mathcal{G}_c} \tilde{\bm{\psi}}_i\right)^{\!\top},
\label{eq:cluster_cov}
\end{equation}
averaged across four half-block grid shifts (a discrete two-dimensional spatial Bartlett/Conley kernel guarding against boundary-straddling correlations in single-slide inference) with two-sided Student-$t_{G-1}$ inference.

\subsection*{Positivity, collinearity, boundary-guard, and lateral-bleed diagnostics}

SpatialCausal enforces estimator-specific abstention gates and diagnostic audits (Supplementary Note~2 and Note~4):
\begin{enumerate}
    \item \textbf{Collinearity and conditioning gates:} Single-exposure partially linear estimation abstains if $\mathbf{H}_i^{\mathrm{state}}$ (or $\mathbf{H}_i^{\mathrm{swap}}$) explains out-of-fold exposure variance at $R^2 \ge 0.95$ or reduces residual exposure SD below $10^{-4}$; joint decomposition abstains if the residual $3 \times 3$ Gram matrix condition number exceeds $10^6$.
    \item \textbf{Overlap gate for quantile AIPW contrasts:} Upper- versus lower-tertile AIPW contrasts ($D_i^{\mathrm{tail}} \in \{0, 1\}$)~\cite{Robins1994DR,Crump2009Overlap} fit buffered propensities $\hat{e}_i = \hat{\mathbb{P}}(D_i^{\mathrm{tail}} = 1 \mid \mathbf{H}_i)$ and abstain if $\mathrm{AUROC}(D^{\mathrm{tail}}, \hat{e}) \ge 0.985$, if trimmed overlap $\hat{e}_i \in (0.05, 0.95)$ retains fewer than $25\%$ of extreme-tertile receivers, or if fewer than $200$ trimmed receivers remain in either arm, without untrimmed fallback.
    \item \textbf{Full-$r_{\mathrm{out}}$ boundary guards and lineage-negative bleed controls:} Alongside the operational $15\,\mu\text{m}$ edge guard, every human cohort is evaluated under a full $75\,\mu\text{m}$ boundary guard excluding receivers whose outer ring intersects a tissue, FOV, or core border, and every co-assay or multiplex imaging analysis reports lineage-restricted sender surface proteins (CD8A, CD3E, CD45) on non-expressing epithelial receivers alongside biological targets.
\end{enumerate}

\subsection*{Perturbation-calibrated surrogate gating and degree-standardized spillover}

To calibrate same-cell observational shift slopes against pooled single-cell CRISPR knockouts without outcome leakage or slide confounding (\textbf{Fig.~\ref{fig:fig4}}), concordant singlets are split by biological cohort or imaging run into disjoint training ($\mathcal{D}_{\mathrm{train}}$), gating ($\mathcal{D}_{\mathrm{gate}}$), and evaluation ($\mathcal{D}_{\mathrm{eval}}$) sets. Let $T_{i,g} \in \{0, 1\}$ denote own-cell assignment to perturbation $g$ versus pooled non-targeting controls, and let $h$ index downstream protein outcomes. For candidate perturbation $g$ (excluding target gene $g$ from panel features $\mathbf{X}_{i,-g}$), an $\ell_2$-regularized logistic classifier ($C = 0.05$) trained on $\mathcal{D}_{\mathrm{train}}$ separates $T_{i,g} = 1$ from $T_{i,g} = 0$ singlets, locking linear weights $(\hat{\mathbf{w}}_g, \hat{b}_g)$ and same-cell surrogate score $\widehat{Q}_{i,g} = \mathbf{X}_{i,-g}^\top \hat{\mathbf{w}}_g + \hat{b}_g$. On $\mathcal{D}_{\mathrm{gate}}$, scores are residualized against slide/run indicators $\mathbf{B}_i$ via ridge regression ($\alpha = 1.0$) to obtain $\widetilde{Q}_{i,g}$, gating first-stage shift $\widehat{\Delta}_g^{Q,\mathrm{gate}} = \bar{\widetilde{Q}}_{1,g} - \bar{\widetilde{Q}}_{0,g}$, Welch $t$-statistic $t_g^{\mathrm{gate}}$, and pooled run-residualized $\mathrm{AUROC}_g^{\mathrm{gate}}$. Candidate $g$ passes gating if and only if
\begin{equation}
\mathrm{AUROC}_g^{\mathrm{gate}} \ge 0.58 \quad \text{and} \quad t_g^{\mathrm{gate}} \ge 3.0.
\label{eq:gate}
\end{equation}
Control audits report separately: (i) sample-size-eligible controls, (ii) controls accepted by the gate, (iii) overall issued calls over all eligible control contrasts, and (iv) conditional error among accepted controls (undefined when zero controls pass). On untouched $\mathcal{D}_{\mathrm{eval}}$, buffered same-cell DML slopes $\widehat{\beta}_{g,h}^Q$ (fitted on $n = 14,000$ hepatocytes sampled from the $43,333$-cell M6 evaluation set; $3$-run cluster SEs) are scaled by the gating-split first-stage shift $\widehat{\Delta}_g^{Q,\mathrm{gate}}$ (with standard error $\widehat{\mathrm{SE}}(\widehat{\Delta}_g^{Q,\mathrm{gate}})$, independent of $\mathcal{D}_{\mathrm{eval}}$ conditional on the locked training weights) to obtain the predicted protein shift $\widehat{\tau}_{g,h}^{\mathrm{pred}} = \widehat{\beta}_{g,h}^Q \widehat{\Delta}_g^{Q,\mathrm{gate}}$ for comparison against the experimental knockout contrast $\widehat{\tau}_{g,h}^{\mathrm{KO}}$, with total uncertainty propagated via the independent-product delta formula (Supplementary Note~3):
\begin{equation}
\widehat{\mathrm{SE}}\!\big(\widehat{\tau}_{g,h}^{\mathrm{pred}}\big) = \sqrt{\big(\widehat{\Delta}_g^{Q,\mathrm{gate}}\big)^2 \, \widehat{\mathrm{SE}}\big(\widehat{\beta}_{g,h}^Q\big)^2 + \big(\widehat{\beta}_{g,h}^Q\big)^2 \, \widehat{\mathrm{SE}}\big(\widehat{\Delta}_g^{Q,\mathrm{gate}}\big)^2 + \widehat{\mathrm{SE}}\big(\widehat{\beta}_{g,h}^Q\big)^2 \, \widehat{\mathrm{SE}}\big(\widehat{\Delta}_g^{Q,\mathrm{gate}}\big)^2}.
\label{eq:delta_se}
\end{equation}
Across passing genes, uncertainty in $\mathrm{RMSE}(\widehat{\tau}^{\mathrm{pred}}) - \mathrm{RMSE}(0)$ is quantified by $5,000$-replicate gene-cluster bootstrap resampling (Supplementary Note~3).

For non-cell-autonomous spillover, consider neutral or unperturbed receiver units $i$ in spatial block $b_i$ whose neighborhood contains $n_{i,g}^{\mathrm{KO}}$ treated senders (knockout $g$), $n_{i,g}^{\mathrm{ctrl}}$ control senders, and $n_{i,g}^{\mathrm{other}}$ other perturbed senders. SpatialCausal defaults to excluding receivers carrying other perturbed neighbors ($n_{i,g}^{\mathrm{other}} > 0$) and restricts to matched degree strata $d_{i,g} = n_{i,g}^{\mathrm{KO}} + n_{i,g}^{\mathrm{ctrl}} \in \{1, \dots, d_{\max}\}$ ($d_{\max} = 3$ default; $d_{\max} = 2$ in sparse hepatocyte rings), comparing pure-knockout ($T_{i,g}^{\mathrm{nbr}} = 1$: $n_{i,g}^{\mathrm{KO}} = d_{i,g}, n_{i,g}^{\mathrm{ctrl}} = 0$) against pure-control ($T_{i,g}^{\mathrm{nbr}} = 0$: $n_{i,g}^{\mathrm{ctrl}} = d_{i,g}, n_{i,g}^{\mathrm{KO}} = 0$) receivers; in the dense Perturb-map clone graph, other-library neighbors are retained while matching on $d_{i,g} = n_{i,g}^{\mathrm{KO}} + n_{i,g}^{\mathrm{ctrl}}$. After residualizing outcome $Y_{i,h}$ on baseline covariates and degree-stratum indicators ($\tilde{Y}_{i,h}$), the degree-by-block standardized H\'ajek spillover estimator is
\begin{equation}
\begin{split}
\widehat{\tau}_{g,h}^{\mathrm{spill}} &= \frac{\sum_i w_{1,i} \tilde{Y}_{i,h}}{\sum_i w_{1,i}} - \frac{\sum_i w_{0,i} \tilde{Y}_{i,h}}{\sum_i w_{0,i}}, \\
w_{1,i} &= \frac{\mathbb{I}(T_{i,g}^{\mathrm{nbr}} = 1)}{\widehat{p}_g(d_{i,g}, b_i)}, \qquad w_{0,i} = \frac{\mathbb{I}(T_{i,g}^{\mathrm{nbr}} = 0)}{1 - \widehat{p}_g(d_{i,g}, b_i)},
\end{split}
\label{eq:hajek}
\end{equation}
where $\widehat{p}_g(d_{i,g}, b_i)$ is the empirical treated fraction in stratum $(d_{i,g}, b_i)$ (borrowing the pooled degree-$d_{i,g}$ fraction for single-arm block strata, clipped to $[0.02, 0.98]$), paired with cluster-robust standard errors and fixed-eligible-set sender-label permutations ($500\text{--}2,000$ permutations)~\cite{Athey2018ExactPvalues}.

\subsection*{Human spatial co-assay and multi-donor CODEX cohorts}

\textbf{Discovery Xenium Human Renal Cell Carcinoma (RCC \#1).} Public 10x Genomics Xenium FFPE human RCC RNA-and-protein co-assay data (https://www.10xgenomics.com/datasets; $465,534$ raw Xenium Onboard Analysis [XOA] segmentations minus $306$ empty cells $= 465,228$ cells; $453,618$ quality-controlled cells with $\ge 10$ transcripts; 405-gene mRNA and 27-plex protein panels) were log-normalized ($\log(1 + 10^4 c_{ig} / T_i)$ for mRNA; log-transformed protein intensities). Annotated T cells ($n = 114,329$) were partitioned into $\text{CD8}^+$ ($n = 91,348$) and other T cells via positive \emph{CD8A} mRNA or CD8A protein above the 25th T-cell percentile. Within-$\text{CD8}^+$ effector state combined standardized Granzyme~B protein ($0.35$) with \emph{GZMB} ($0.25$), \emph{PRF1} ($0.20$), \emph{GZMA} ($0.10$), and \emph{CCL5} ($0.10$) mRNA. Common ring-eligible $\text{PanCK}^+$ tumor receivers required $n_i^{\mathrm{ring}} \ge 5$ and $n_{i,\mathrm{CD8}}^{\mathrm{ring}} \ge 2$ ($n = 58,718$ screened; $n = 57,777$ complete cases across A1--A6 and joint fits). Baseline covariates $\mathbf{L}_i$ comprised log cell area, log nucleus area, log transcript counts, and segmentation-method indicators ($500\,\mu\text{m}$ blocks, $246$ nominal blocks, $123$ effective inference clusters in A4, $200\,\mu\text{m}$ purge, $4$ folds). Regional concordance aggregated eligible receivers into $741$ contiguous $250\,\mu\text{m} \times 250\,\mu\text{m}$ regions ($\ge 25$ receivers) and compared all $10,719$ pairs matched within $|\Delta \pi_{\mathrm{CD8}}| \le 0.015$ and differing by $|\Delta \bar{Z}_{\mathrm{CD8}}^{\mathrm{ring}}| \ge 0.35$.

\textbf{External Replication Xenium Human Clear-Cell RCC (ccRCC \#2).} A second 10x Genomics Xenium FFPE human clear-cell RCC RNA-and-protein co-assay specimen (AcePix Biosciences; experiment UUID 40682085-6a87-4bff-9240-712c1e3ecd16; 477-gene mRNA panel and 27-plex protein panel; $690,322$ raw segmentations; $630,355$ quality-controlled cells with $\ge 10$ transcripts; distinct experiment UUIDs with no patient identifiers in public metadata, Supplementary Table~S8) was analyzed under a locked protocol mirroring RCC \#1. Weighted-nearest-neighbor clustering identified $35,187$ ring-eligible $\text{CA9}^+$ neoplastic ccRCC receivers across $206$ effective spatial clusters ($500\,\mu\text{m}$ blocks, $200\,\mu\text{m}$ purge, $4$ folds). The identical five-marker $\text{CD8}^+$ effector state (plus an RNA-only sensitivity with and without receiver CD8A/CD3E/CD45 bleed adjustment), literal discovery tumor annotation sensitivity, five displaced reference lineages, matched cross-validated ridge comparator, full $75\,\mu\text{m}$ boundary guard ($n = 33,070$, $94.0\%$ retained), and $3 \times 3$ radius grid spanning $r_{\mathrm{in}} \in \{10, 15, 20\}\,\mu\text{m}$ and $r_{\mathrm{out}} \in \{50, 75, 100\}\,\mu\text{m}$ were evaluated (Supplementary Table~S8).

\textbf{CosMx Human Breast Carcinoma.} Public Bruker Spatial Biology CosMx FFPE breast carcinoma data (https://nanostring.com/products/cosmx-spatial-molecular-imager/ffpe-dataset/; $83,564$ cells, $73,581$ lineage-annotated; whole-transcriptome mRNA and 68-plex protein panels) were scaled at $0.120280519\,\mu\text{m}\,\text{px}^{-1}$. Excluding receivers within $15\,\mu\text{m}$ of any FOV edge yielded $n = 17,006$ FOV-interior ring-eligible tumor receivers ($n_i^{\mathrm{ring}} \ge 4$, $n_{i,\mathrm{T}}^{\mathrm{ring}} \ge 2$) across $270$ spatial blocks ($300\,\mu\text{m}$ width, $190\,\mu\text{m}$ purge, $4$ folds), alongside full $75\,\mu\text{m}$ tissue ($94.9\%$ retained) and per-FOV ($59.0\%$ retained) boundary-guard sensitivities. T-cell effector state combined Granzyme~A ($0.35$) and PD-1 ($0.15$) log-protein with \emph{GZMB} ($0.20$), \emph{IFNG} ($0.15$), \emph{PRF1} ($0.10$), and \emph{CCL5} ($0.05$) mRNA, alongside an RNA-only sender sensitivity adjusted for receiver CD3 and CD45 protein bleed (Supplementary Table~S6).

\textbf{Sch\"urch 35-Patient Human Colorectal Cancer CODEX Cohort.} Single-cell 56-marker CODEX data across $140$ TMA cores from $35$ stage~III--IV colorectal cancer patients ($17$ Crohn's-like reaction [CLR], $18$ diffuse inflammatory infiltration [DII])~\cite{Schurch2020CRC,Schurch2020Mendeley} were retrieved from Mendeley Data ($258,385$ raw rows; $251,028$ quality-controlled tissue cells; $0.377442\,\mu\text{m}\,\text{px}^{-1}$ calibration). Within-core neighborhoods with a $15\,\mu\text{m}$ core-edge guard yielded $22,824$ ring-eligible pure tumor receivers ($n_i^{\mathrm{ring}} \ge 4$, $n_{i,\mathrm{CD8}}^{\mathrm{ring}} \ge 2$, $\ge 76$ receivers in every donor), alongside a full $75\,\mu\text{m}$ core-edge guard ($n = 16,279$, $71.3\%$ retained). Intensities were transformed via $\mathrm{arcsinh}(x / 150)$ and standardized across tumor receivers. Continuous $\text{CD8}^+$ effector state combined within-$\text{CD8}^+$ standardized Granzyme~B ($0.35$), PD-1 ($0.25$), LAG-3 ($0.15$), ICOS ($0.15$), and T-bet ($0.10$), with sensitivity checks substituting the original authors' gated $\text{CD8}^+\text{PD-1}^+ + \text{CD8}^+\text{ICOS}^+ + \text{CD8}^+\text{Ki-67}^+$ sum or Granzyme~B alone. Pooled models used 5-fold donor-grouped cross-fitting ($35$-donor Liang--Zeger SEs, $t_{34}$), matched cross-validated ridge, and $35$-fold leave-one-donor-out $\Delta R^2$. Within-core sensitivity models subtracted each core's mean from outcomes, globally standardized state, abundance, their interaction, and nuisance covariates before donor-held-out cross-fitting, both with and without receiver CD8/CD3/CD45 bleed adjustment and at $35\text{--}100\,\mu\text{m}$ ($n = 28,420$). Within-donor ridge DML models constructed core-local neighborhoods, offset core $x$-coordinates by $3,000\,\mu\text{m}$, and split $180\,\mu\text{m}$ blocks sorted along the longest axis into $3$ contiguous one-dimensional strips ($170\,\mu\text{m}$ purge, fixed ridge $\alpha = 10$, single-grid block SEs; evaluable in $23/35$ donors versus $0/35$ under 2D interleaved blocks), combined via DerSimonian--Laird and Hartung--Knapp--Sidik--Jonkman (HKSJ) random-effects meta-analysis. Core concordance compared $681$ cross-donor pairs among $120$ cores ($\ge 15$ receivers) matched within $0.25\,\text{SD}$ on $\text{CD8}^+$ fraction and differing by $\ge 0.75\,\text{SD}$ in $\text{CD8}^+$ state.

\subsection*{Spatial CRISPR perturbation cohorts and platform census}

\textbf{PerturbMulti Mouse Liver.} Processed 209-gene MERFISH ($2,206,191$ cells) and 18-channel sequential imaging archives ($99,294$ cells, $508$ barcodes; $14$ proteins and $4$ abundant RNAs: \emph{Alb}, polyT, rRNA, and mtRNA)~\cite{Saunders2025PerturbMulti} were linked by cell ID ($93,848$ cells) and restricted to RNA--protein concordant singlets ($79,048$ singlets; $75,353$ hepatocytes). All three runs of cohort M6 ($43,333$ hepatocytes) formed $\mathcal{D}_{\mathrm{eval}}$, while the remaining eight runs formed disjoint $\mathcal{D}_{\mathrm{train}}$ ($6$ runs; $17,118$ hepatocytes) and $\mathcal{D}_{\mathrm{gate}}$ ($2$ runs; $14,902$ hepatocytes). Sample-size eligibility required $\ge 20$ training, $\ge 15$ gating, and $\ge 25$ evaluation singlets ($157/202$ target genes, $15/50$ non-targeting control guides, $0/53$ technical blank barcodes). Bystander spillover evaluated an operational contact-free subpopulation of unperturbed Kupffer and endothelial receivers (excluding receivers with $\le 15\,\mu\text{m}$ perturbed neighbors to prevent direct MERFISH membrane bleed) with $\ge 1$ single-guide hepatocyte sender in $(15, 55]\,\mu\text{m}$ ($500$ fixed-eligible-set permutations).

\textbf{Perturb-map Mouse Lung Adenocarcinoma (MICSSS and Visium).} Curated lesion polygons ($82$ serial-section files across $8$ mice and $41$ lung lobes; BioStudies S-BIAD267) were paired with Pro-Code assignments and radial immune shells ($0.1 R\text{--}1.0 R$ intratumoral; $1.0 R\text{--}1.1 R$ exterior host ring; $2,192$ polygon-matched lesions)~\cite{Dhainaut2022PerturbMap}. Contrasts against \emph{F8} controls ($n = 74$ lymphoid across $7$ mice; $n = 57$ myeloid) residualized $\log(1 + x)$-transformed standardized densities on log lesion area and lobe fixed effects, reporting $8$-mouse Liang--Zeger CIs ($t_7$), LOMO ranges, and $1,000$ within-lobe permutations; radial profiles computed exact paired within-mouse $\text{CD4}^+ + \text{CD8}^+$ sums. Inter-lesion boundary distances ($0.50\,\mu\text{m}\,\text{px}^{-1}$) tested \emph{Tgfbr2} and \emph{Socs1} sender clones against a seven-gene neutral pool (\emph{F8}, \emph{Cd63}, \emph{Fas}, \emph{Tnfrsf10b}, \emph{Fzd1}, \emph{Cd81}, \emph{Akt2}) via equation~\eqref{eq:hajek}, alongside $16$-test Benjamini--Hochberg adjustment and $1,999$ within-lobe label permutations recomputing eligibility and weights for \emph{F8}-only and \emph{Tgfbr2}-minus-\emph{Socs1} genotype-swap checks. Paired 10x Visium sections (GSE193460; $4$ sections, $7,627$ in-tissue spots, $5,995$ non-lesion spots) were mapped to their three official mice (sections KP1 and KP2 to mouse~4; KP3 to mouse~5 with zero \emph{Tgfbr2} islands; KP4 to mouse~7), yielding two focal mice in the restricted \emph{Tgfbr2} island adjacency contrast ($16$ versus $83$ eligible control islands out of $91$ total in mice~4 and~7; $78$ versus $1,842$ non-lesion spots; $16$ versus $114$ islands and $78$ versus $2,341$ spots when pooling mouse~5 control spots) and three mice in mouse-grouped buffered observational DML ($n = 2,748$ perilesional spots, $t_2$ inference; regressing perilesional TGF-$\beta$ program expression on neighboring sender-score state, Supplementary Table~S5).

\textbf{Extended Data Spatial Perturb-seq and Perturb-DBiT Audits.} Stereo-seq brain GSE274447 ($3$ chips, $229,775$ cellbins, $18$ sgRNA features)~\cite{Shen2026SpatialPerturbSeq} and all $14$ deposited Perturb-DBiT GSE319277 guide-count text files ($11$ GSM accessions, $17,547$ positive pixel records after grouping coordinate-format files such as GSM9514746 by pixel pair (BA, BB) and deduplicating positive guides per pixel)~\cite{Baysoy2026PerturbDBiT} were audited against a minimum threshold of $10$ clean single-control or control-only spatial units per chip or file (Supplementary Note~4).

\subsection*{Real-geometry simulations and communication tool benchmarks}

Monte Carlo simulations extracted real cell coordinates, areas, and seven observed cell lineages across a contiguous $3.8\,\text{mm} \times 3.8\,\text{mm}$ Xenium RCC \#1 subregion ($100,984$ cells; $14,360$ eligible tumor receivers) and generated $250$ replicates across eight worlds ($2,000$ tissues) using deterministic world-specific seeds and $250$ spectral random Fourier features at length scales $\ell = 150\,\mu\text{m}$ (sender state), $\ell = 60\text{--}90\,\mu\text{m}$ (independent-field homophily null), and $\ell = 20\,\mu\text{m}$ (micro-niche equivalence boundary), plus $100$ fresh paired null replicates testing shared $150\,\mu\text{m}$ fields and $15\text{--}25\,\mu\text{m}$ or $15\text{--}30\,\mu\text{m}$ bleed tails, an auxiliary $200$-replicate spatial-range grid across $\ell \in \{30, 60, 150, 300\}\,\mu\text{m}$, and a factorial calibration audit separating nuisance learner, splitting geometry, and variance estimator (Supplementary Note~4). Native CellChat, LIANA+, SpatialDM, and COMMOT were evaluated across $240$ shared LIANA consensus ligand--receptor pairs on Xenium RCC \#1 and CosMx breast carcinoma (both within-cohort and via zero-shot transfer of RCC \#1 scores to CosMx breast) against frozen same-cell protein-support labels, reporting both the archived $0\text{--}75\,\mu\text{m}$ disk score and the recomputed $15\text{--}75\,\mu\text{m}$ outer-ring score with $3,000$-draw grouped paired bootstraps against COMMOT. The nine-axis Xenium decoy panel benchmarked outer-ring state DML against disk co-expression, abundance DML, and gradient-boosted paraview variance-gain models inspired by MISTy~\cite{Tanevski2022MISTy}.

\subsection*{Statistics and reproducibility}

All statistical tests are two-sided. Uncertainty is quantified via Liang--Zeger cluster-robust standard errors across spatial blocks ($G = 246$ nominal grid blocks / $123$ effective inference clusters in RCC \#1; $G = 206$ in ccRCC \#2; $G = 270$ in CosMx breast) or biological specimens ($G = 35$ CRC patients; $G = 8$ Perturb-map MICSSS mice; $G = 3$ Perturb-map Visium mice; $G = 3$ PerturbMulti evaluation runs), with four-offset shifted-block variance averaging on single-slide analyses, delta-method first-stage uncertainty propagation and gene-cluster bootstrapping in PerturbMulti, HKSJ random-effects meta-analysis across $23$ within-donor CRC fits, and $500\text{--}2,000$ fixed-eligible-set sender-label permutations for spillover contrasts. Automated unit tests ($5/5$ passing) and focused audit scripts ($6/6$ passing) in the bundled software package verify zero shared senders across buffered folds, overlap abstention, degree-standardized spillover, batch-orthogonal gating, exact control denominators, and numerical agreement with every summary table (Supplementary Note~4).

\subsection*{Large language model disclosure}

Large language models (Gemini and GPT) assisted with code verification and manuscript editing; all analyses, mathematical proofs, primary-source bibliography records, and scientific claims were verified by the authors.

\subsection*{Reporting summary}

Further information on research design is available in the Nature Portfolio Reporting Summary linked to this article.

\section*{Data availability}

All datasets analyzed in this study are publicly available from third-party repositories:
10x Genomics Xenium Human Renal Cell Carcinoma FFPE RNA+Protein co-assay (RCC \#1) and independent 10x Genomics Xenium FFPE Human Clear-Cell RCC RNA+Protein co-assay (ccRCC \#2, AcePix Biosciences, sample 40682085-6a87-4bff-9240-712c1e3ecd16) at https://www.10xgenomics.com/datasets;
Bruker Spatial Biology CosMx Human Breast FFPE Multiomic dataset at https://nanostring.com/products/cosmx-spatial-molecular-imager/ffpe-dataset/;
Sch\"urch et al.\ 35-patient human colorectal cancer CODEX cohort~\cite{Schurch2020CRC,Schurch2020Mendeley} at Mendeley Data (doi:10.17632/mpjzbtfgfr.1);
Saunders et al.\ PerturbMulti mouse liver MERFISH and protein CRISPR screen~\cite{Saunders2025PerturbMulti} at HuggingFace (\url{https://huggingface.co/datasets/xingjiepan/PerturbMulti});
Dhainaut et al.\ Perturb-map mouse lung MICSSS polygons and single-cell tables~\cite{Dhainaut2022PerturbMap} at EMBL-EBI BioStudies (S-BIAD267) and paired Visium spatial transcriptomics at NCBI GEO (GSE193460);
Shen et al.\ Brain Spatial Perturb-seq~\cite{Shen2026SpatialPerturbSeq} at GEO (GSE274447); and
Baysoy et al.\ Perturb-DBiT spatial CRISPR libraries~\cite{Baysoy2026PerturbDBiT} at GEO (GSE319277).
All machine-readable derived summary tables underlying every figure and statistic are bundled with the submission archive and indexed in Supplementary Tables~S1--S8.

\section*{Code availability}

The self-contained SpatialCausal Python package, automated unit tests, simulation and cohort analysis scripts, exploratory and reproducible R Markdown notebooks, and figure-generation code (Supplementary Note~4) are openly available under the MIT License at \url{https://github.com/AsiaeeLab/spatialcausal}.

\section*{Acknowledgements}

The authors thank colleagues in the Department of Biostatistics at Vanderbilt University Medical Center for helpful discussions on spatial causal inference and experimental interference.

\section*{Funding}

This work was supported by institutional research funds from the Department of Biostatistics, Vanderbilt University Medical Center.

\section*{Author contributions}

A.A., S.M., and H.S.\ conceived the study and developed the methodological framework. S.M.\ contributed causal-inference methodology and preliminary data analyses. H.S.\ contributed to software design and computational methodology. A.A.\ led the theoretical development, SpatialCausal software implementation, multi-cohort analyses, figure generation, and manuscript drafting. All authors reviewed and revised the manuscript.

\section*{Competing interests}

The authors declare no competing interests.

\section*{Extended Data}
\setcounter{figure}{0}
\renewcommand{\theHfigure}{ed.\arabic{figure}}
\renewcommand{\figurename}{Extended Data Fig.}

\begin{figure}[h!]
\centering
\includegraphics[width=\textwidth]{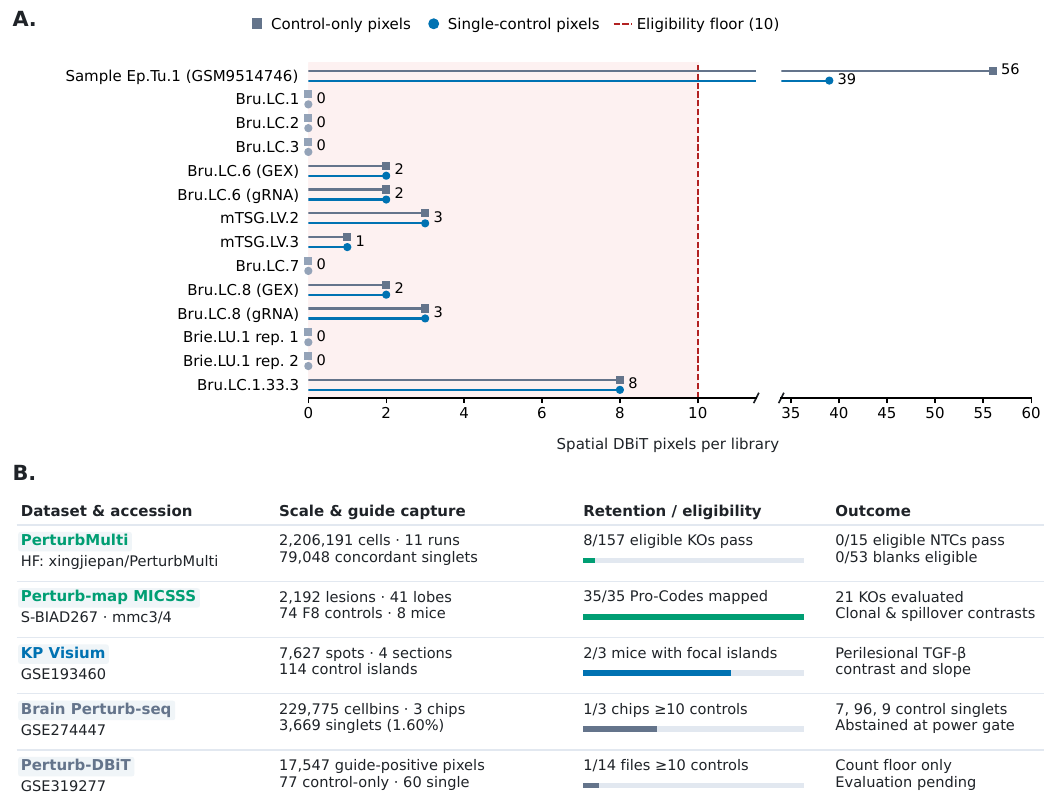}
\caption{\textbf{Control-pixel attrition in Perturb-DBiT and five-cohort spatial CRISPR provenance census.}
\textbf{A.} Broken-axis lollipop plot of per-file spatial DBiT control-only pixels carrying zero target-gene guides (slate squares) versus single-control pixels carrying exactly one distinct control guide and zero target guides (blue circles) across all $14$ deposited sgRNA count text files ($11$ GSM accessions; $17,547$ positive pixel records total). Dashed red line and shaded zone mark the minimum per-library eligibility floor ($n = 10$ clean control pixels); one file (GSM9514746, Sample Ep.Tu.1: $56$ control-only, $39$ single-control) clears the floor while $13/14$ ($92.9\%$) fall below $10$.
\textbf{B.} Visual provenance, guide-call capture, retention proportion, and post-gate outcome summary across the five spatial CRISPR datasets audited in this study (Perturb-map MICSSS evaluates $21$ power-eligible knockouts among $35$ Pro-Code library targets; KP Visium denotes paired Kras/p53 lung sections).}
\label{fig:ed1}
\end{figure}

\begin{figure}[h!]
\centering
\includegraphics[width=\textwidth]{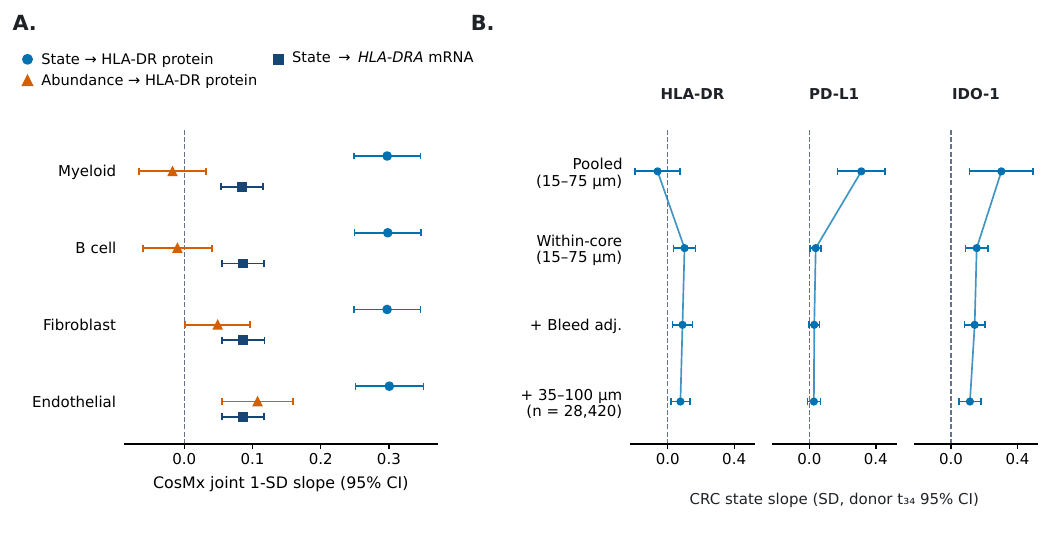}
\caption{\textbf{Displaced-reference sensitivity on CosMx breast carcinoma and specification trajectories on 35-patient human CRC CODEX.}
\textbf{A.} Horizontal joint 1-SD shift estimates ($\pm 1.96$ Liang--Zeger cluster s.e.\ across $270$ spatial blocks) on FOV-interior CosMx breast carcinoma tumor epithelial receivers ($n = 17,006$) across four displaced reference cell types ordered by abundance slope, comparing T-cell effector state on HLA-DR protein (blue circles), T-cell abundance on HLA-DR protein (vermilion triangles), and T-cell effector state on \emph{HLA-DRA} mRNA (navy squares).
\textbf{B.} Connected specification trajectories of $35$-patient human CRC CODEX $\text{CD8}^+$ state 1-SD slopes ($G = 35$ donor clusters, donor $t_{34}$ 95\% CI) faceted across HLA-DR, PD-L1, and IDO-1 from pooled $15\text{--}75\,\mu\text{m}$ ($n = 22,824$) through within-core centering, receiver CD8/CD3/CD45 bleed adjustment, and the wider $35\text{--}100\,\mu\text{m}$ ring ($n = 28,420$), visually separating IDO-1 stability from PD-L1 within-core collapse and HLA-DR unmasking.}
\label{fig:ed2}
\end{figure}

\begin{figure}[h!]
\centering
\includegraphics[width=\textwidth]{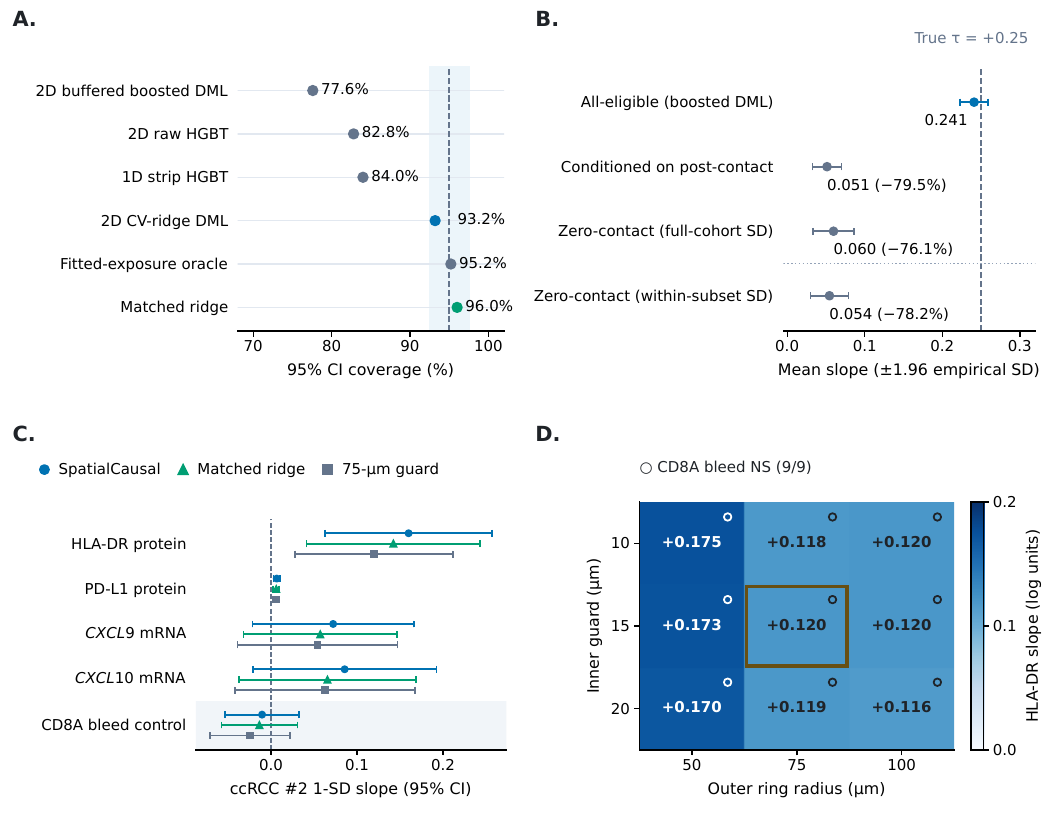}
\caption{\textbf{Factorial interval calibration, common-scale W5 collider decomposition, and locked 690,322-cell external ccRCC replication.}
\textbf{A.} Cleveland dot plot of factorial W1 95\% confidence-interval coverage (\%) across $n = 250$ real-geometry replicates comparing two-dimensional buffered boosted DML ($77.6\%$), raw histogram gradient-boosted trees (HGBT, $82.8\%$), one-dimensional strip HGBT ($84.0\%$), two-dimensional buffered cross-validated ridge DML ($93.2\%$), fitted-exposure generating-equation oracle ($95.2\%$), and direct matched ridge ($96.0\%$). Dashed line and shaded band mark nominal $95\%$ coverage.
\textbf{B.} Horizontal common-scale decomposition of the W5 contact-recruitment collider across $n = 250$ replicates (dashed vertical line, true $\tau = +0.25$; whiskers, $\pm 1.96$ empirical SD): all-eligible outer-ring estimation (boosted $0.241$; buffered CV-ridge $0.251$), conditioning all receivers on post-signaling contact ($0.051$, $-79.5\%$ collider bias), and zero-contact restriction on the common full-cohort SD scale ($0.060$, $-76.1\%$ true selection-collider bias) versus within-subset SD scale ($0.054$, $-78.2\%$ total; separated by dotted line).
\textbf{C.} Locked external replication in the independent $690,322$-cell ($630,355$ QC; $35,187$ ring-eligible $\text{CA9}^+$ receivers; $206$ blocks) Xenium FFPE human ccRCC \#2 specimen, comparing single-exposure SpatialCausal ring state (blue circles), matched ridge (green triangles), and full $75\,\mu\text{m}$ tissue-boundary guard ($n = 33,070$, slate squares; $\pm 1.96$ cluster s.e.) across HLA-DR protein, PD-L1 protein, \emph{CXCL9} mRNA, \emph{CXCL10} mRNA, and lineage-negative CD8A bleed control (shaded gray).
\textbf{D.} Prespecified $3 \times 3$ radius-grid sensitivity of ccRCC \#2 tumor HLA-DR protein state slopes across inner contact radii $r_{\mathrm{in}} \in \{10, 15, 20\}\,\mu\text{m}$ and outer ring radii $r_{\mathrm{out}} \in \{50, 75, 100\}\,\mu\text{m}$ under full-$r_{\mathrm{out}}$ boundary guards (color scale $0.0\text{--}0.2$ log units; gold box outlines the primary $15\text{--}75\,\mu\text{m}$ ring, $+0.120$; all $9/9$ cells positive, $+0.116\text{--}+0.175$, $P \le 0.021$; open circle in upper-right corner confirms matched CD8A bleed 95\% CI includes zero in all $9/9$ cells).}
\label{fig:ed3}
\end{figure}

\clearpage
\bibliography{spatial_causal_nmeth}

\end{document}